\ifdefined\XeTeXversion\else\pdfoutput=1\fi
\documentclass{article}

\usepackage[accepted]{amd}

\newcommand{\AMDlogo}{\includegraphics[height=0.28in]{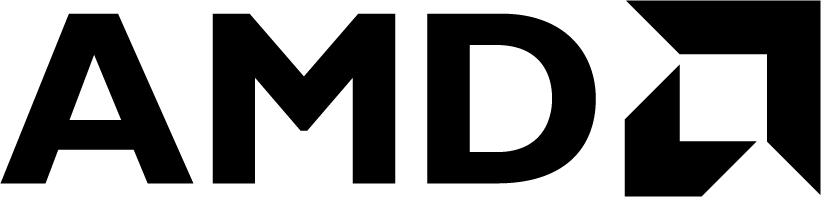}}

\usepackage[utf8]{inputenc}
\usepackage[T1]{fontenc}

\usepackage{amsmath}
\usepackage{amssymb}
\usepackage{booktabs}
\usepackage{graphicx}
\usepackage{multirow}
\usepackage{xcolor}
\usepackage{microtype}
\usepackage{adjustbox}
\usepackage{xurl}
\usepackage{hyperref}
\hypersetup{colorlinks=true, linkcolor=black, citecolor=black, urlcolor=blue}

\newcommand{\ci}[2]{{\scriptsize[#1,\,#2]}}


\amdtitlerunning{Gordian: Upcycling Transformers into Position-Free Long-Context Hybrids}

\begin{document}

\icmltitle{Gordian: Cutting the Knot to Upcycle Transformers\\ into Position-Free Long-Context Hybrids}

\begin{icmlauthorlist}
\icmlauthor{Vansh Bhatia}{cor}\quad
\icmlauthor{Mehdi Rezagholizadeh}{cor}\quad
\icmlauthor{Aref Jafari}{}\\[2pt]
\icmlauthor{Vikram Appia}{}\quad
\icmlauthor{Zhenyu Gu}{}\quad
\icmlauthor{Emad Barsoum}{}
\end{icmlauthorlist}

\begin{center}
 Advanced Micro Devices, Inc.\\[3pt]
{\small \amdcorrespondingsymbol\ Corresponding authors: \texttt{\{vansh.bhatia, mehdi.rezagholizadeh\}@amd.com}}
\end{center}
\vspace{0.5\baselineskip}

\begin{abstract}
Hybrid language models interleave linear-attention or state-space layers with a few softmax-attention layers.
Because the recurrent layers encode token order, hybrids pretrained from scratch can drop positional encodings,
but the cheap route to a hybrid, upcycling a pretrained transformer, inherits the teacher's rotary embeddings
(RoPE) and their limit at the trained length. Gordian removes RoPE during upcycling, with no pretraining, once two
things are right. Timing: removed late in distillation, RoPE costs 7.3 points that the model never recovers;
removed on random steps early, it costs little. Memory: past the trained window the hybrid fails not in attention
but in the linear layers that now carry position, which keep more history than they saw in training; a
training-free memory floor and attention temperature correct this, and CARVE places the attention layers. On eight hybrids from four base models, our
NoLo models stay within 3 points of their RoPE twins inside the trained window in 22 of 24 cells and match or beat
them at 256k, four times the trained length, while decoding 3$\times$ faster than the dense base with 3\% of its
KV cache. On natively pretrained Qwen3.5, NoPE leads its RoPE twin at 2B and is level at 4B except at 128k; pretrained from
scratch, it also beats RoPE.
(Code and models will be released soon.)
\end{abstract}

\section{Introduction}
\begin{figure*}[t]
\centering
\includegraphics[width=\textwidth]{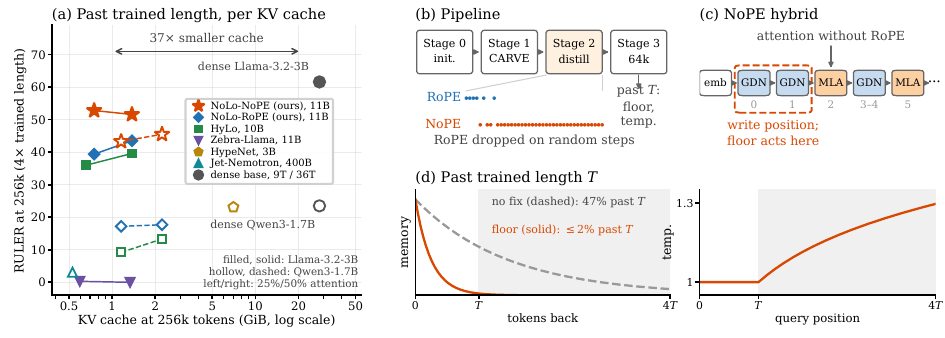}
\caption{(a) RULER at 256k (4$\times$ the trained length) against KV cache for the 64k-trained models of
Table~\ref{tab:main}; NoLo-NoPE leads every hybrid on both bases. (b) Gordian; RoPE is dropped on random steps of
the 8k distillation. (c) The GDN layers before the first attention layer write position. (d) Past $T$ the floor
cuts their long memory and the temperature sharpens attention; both are the identity up to $T$.}
\label{fig:method}
\end{figure*}
\label{sec:intro}

Language models increasingly work as agents whose context grows with every step past their trained length. Two
things limit them there:
the KV cache of softmax attention grows with the context, and most models lose accuracy past their trained
length \citep{press2022alibi,hsieh2024ruler}. Hybrid models address the first: they replace most attention layers with linear-attention or state-space
layers of constant-size state and keep a few attention layers for exact retrieval
\citep{de2024griffin,botev2024recurrentgemma,lieber2024jamba,ren2025samba,minimax2025,kimi2025linear,qwen2025next}. \emph{Upcycling} converts a
pretrained transformer into a hybrid layer by layer and distills it, instead of spending trillions of pretraining
tokens \citep{wang2024mamba}: X-EcoMLA \citep{li2025xecomla} converts attention into multi-head latent attention (MLA;
\citealp{deepseek2024v2}), Zebra-Llama \citep{yang2025zebra} pairs MLA with Mamba layers placed by SMART, a
sensitivity-based layer selection, and HyLo \citep{fashi2026hylo} initializes MLA and Gated DeltaNet (GDN;
\citealp{yang2025gdn}) layers from the teacher's attention and distills at 64k, keeping 4--5\% of the KV cache.
This paper addresses the second limit, length.

Most upcycled hybrids keep the teacher's RoPE \citep{su2024roformer}, extended with YaRN \citep{peng2024yarn},
although RoPE is what limits a transformer past its trained length \citep{press2022alibi,chen2023pi,peng2024yarn}.
Pretrained hybrids show it is not needed: Jamba \citep{lieber2024jamba}, Kimi Linear \citep{kimi2025linear},
Nemotron-H \citep{nvidia2025nemotronh} and Granite 4.0 \citep{ibm2025granite4} use position-free (NoPE) attention
and leave order to the recurrent layers, while MiniMax-01 \citep{minimax2025}, Falcon-H1 \citep{zuo2025falconh1},
Zamba2 \citep{glorioso2024zamba2}, Qwen3-Next \citep{qwen2025next} and Qwen3.5 \citep{qwen2026qwen35} keep RoPE. That a hybrid \emph{pretrained} without RoPE works is thus
largely settled. Whether an already pretrained RoPE transformer can be \emph{converted} into a NoPE hybrid is
open, and the evidence so far says no. HyLo tried: an 8k-trained hybrid without RoPE beat its RoPE counterpart
inside the window (51.1 vs 44.1 RULER at 8k), then scored 4.8 at 16k and 0.0 at 64k, and HyLo concluded that
NoPE brings no long-context gain when upcycling \citep{fashi2026hylo}. HypeNet \citep{chen2026halo} drops RoPE
from attention at conversion but moves it into the linear layers and changes their architecture. We find why
plain NoPE upcycling fails and fix it, with no RoPE, no pretraining and no architectural change. Our contributions:
\begin{enumerate}\itemsep0pt
\item \textbf{Diagnosis.} Past the window, upcycled NoPE hybrids fail not in attention but in the linear layers
that give it position, which keep more history than they saw in training. We show this by intervention
(recomputing the early linear layers on sliding windows restores the loss) and by measuring their memory, state
rank and position signal (\S\ref{sec:floor}).
\item \textbf{Gordian.} A recipe that makes position-free upcycling work with no architectural change: remove
RoPE on random steps early in distillation (0.6 points inside the window at 25\% of the data and 2.3 at the full
budget, against 7.3 for late removal,
\S\ref{sec:removal}), then apply two training-free fixes set by the trained length alone, a memory floor on the
early linear layers and a per-token attention temperature, both the identity inside the window
(\S\ref{sec:floor}). Like the Gordian knot, RoPE is cut rather than extended.
\item \textbf{CARVE.} Without RoPE, attention does all exact retrieval, so where it sits matters more. CARVE
(Choosing Attention by Retrieval Via Elimination) scores whole layouts by a teacher-forced retrieval objective and
removes attention layers by backward elimination, with no spacing prior (\S\ref{sec:layers}).
\item \textbf{NoLo models.} On eight hybrids from four base models (Llama and Qwen, 1B to 8B), NoLo-NoPE matches
or beats its RoPE twin NoLo-RoPE at 256k on every one: by 4.5 to 28 RULER points against the twin with YaRN on
seven (4.5 to 20.8 against each twin's better setting, App.~\ref{app:more}) and a tie within error on the eighth.
Inside the window it is ahead or within 3 points in 22 of 24 cells. From 11 to 12B tokens in the main
distillation stages, NoLo-NoPE beats the public HyLo, HypeNet, Zebra-Llama and Mamba-in-the-Llama hybrids at every
RULER length on Llama-3.2-3B and Qwen3, and NoLo-RoPE does too except against HypeNet at 256k
(Figure~\ref{fig:method}a); at 256k NoLo decodes 3$\times$ faster than the dense base with 3\% of its KV
cache (\S\ref{sec:results}, Figure~\ref{fig:main}). On natively pretrained Qwen3.5, NoPE leads at 2B and is level
at 4B except at 128k. In 3B hybrids pretrained from scratch, NoPE beats a
token-matched RoPE twin at the trained length at every stage (\S\ref{sec:pretrain}).
\end{enumerate}

\section{Related work}

\paragraph{Upcycling transformers into hybrids.} Mamba-in-the-Llama \citep{wang2024mamba}, X-EcoMLA, Zebra-Llama
and HyLo (\S\ref{sec:intro}) all keep RoPE. HALO's HypeNet \citep{chen2026halo}
moves RoPE into modified linear layers. Layers are selected by
even spacing, SMART's sensitivity scores with a spacing rule, KL-guided importance \citep{li2025klguided} or HALO's
per-layer drops; CARVE scores layouts by retrieval and, as in pretrained hybrids \citep{bae2025hybrid}, keeps
early layers linear.

\paragraph{Removing positional encodings.} NoPE transformers learn position implicitly
\citep{haviv2022nope,kazemnejad2023nope} but extrapolate poorly through distracted attention
\citep{wang2024nopelength}. Recent models mix NoPE and RoPE layers \citep{yang2025ropetonope,meta2025llama4,puvvada2025swan},
and \citet{liu2026mechanics} study position in
pretrained hybrids. DroPE \citep{gelberg2025drope} drops RoPE from a dense transformer after pretraining, keeping the full KV
cache.

\paragraph{Length extension.} PI, NTK scaling, YaRN and LongRoPE rescale rotary frequencies
\citep{chen2023pi,peng2024yarn,ding2024longrope}; length-dependent attention scaling includes log-$n$ scaling
\citep{chiang2022overcoming,bai2023qwen}, Scalable-Softmax \citep{nakanishi2025ssmax} and SWAN's dynamic scaling,
adopted by HypeNet; our temperature is a per-token form of YaRN's curve. For SSMs, DeciMamba
\citep{benkish2025decimamba}, LongMamba \citep{ye2025longmamba} and MambaExtend \citep{azizi2025mambaextend}
filter tokens or rescale the discretization, and Stuffed Mamba \citep{chen2024stuffed} forgets more everywhere;
our floor shortens only the heads that remember too long.

\section{Gordian}
\label{sec:method}

\subsection{Pipeline}
\label{sec:setup}

\paragraph{Models.} We convert Llama-3.2-3B-Instruct \citep{grattafiori2024llama3} with Llama-3.1-8B-Instruct as
the distillation teacher, and Qwen3-1.7B \citep{yang2025qwen3} with Qwen3-8B, each into a 25\%-attention (7 MLA +
21 GDN) and a 50\%-attention (14 + 14) hybrid of 28 layers; Llama-3.2-1B-Instruct, with the same teacher, becomes
a 4 + 12 and an 8 + 8 hybrid of 16 layers, matching HyLo's 1B checkpoints, and Llama-3.1-8B-Instruct,
its own teacher, an 8 + 24 hybrid of 32 layers. The student keeps the teacher's embeddings and MLPs;
each attention layer becomes either MLA or GDN.

\paragraph{Stages.} Table~\ref{tab:stages} and Figure~\ref{fig:method}b give the pipeline. Stage 0 follows HyLo: all-MLA and all-GDN versions
of the base model are initialized from its attention weights (App.~\ref{app:train}) and aligned layer by layer,
each layer fed the teacher's hidden states, with intermediate-layer distillation (ILD) at 2k. Stage 1 (CARVE, \S\ref{sec:layers}) picks which layers stay MLA, from forward passes of
the Stage-0 models. Stage 2 is the main distillation: the assembled hybrid learns to match the teacher's output
distribution (KL loss on the logits, no cross-entropy) on 8k sequences of HyLo's SFT mix (instruction, math,
reasoning and long-document QA), and RoPE is removed during the first 30\% of this stage (\S\ref{sec:removal}).
Stage 3 extends the context: it continues on the last 10\% of the mix, repacked into 64k sequences, at half the
learning rate; these tokens were already seen at 8k, so the stage adds length, not data. Past the trained length
$T$, NoPE hybrids run with the training-free floor and temperature (\S\ref{sec:floor}). HyLo instead distills on
the whole mix at 64k. To isolate the effect of removing RoPE, we train every NoPE model alongside a \emph{RoPE
twin} with the same layers, data and schedule (details in App.~\ref{app:train}).

\begin{table}[t]
\centering\small
\setlength{\tabcolsep}{3pt}
\begin{tabular}{lllll}
\toprule
 & Stage & len. & tokens & trains \\
\midrule
0 & Init.\ + ILD & 2k & $\le$2B & MLA, GDN \\
1 & CARVE & 2k & forward only & --- \\
2 & Distill, drop RoPE & 8k & 10.2B & hybrid \\
3 & 64k stage & 64k & 1.0B & hybrid \\
3b & 2nd 64k stage (8B) & 64k & 1.0B & hybrid \\
4 & Key--value (Llama) & 64k & 1.0B & hybrid \\
 & Past $T$: floor, temp. & --- & 0 & --- \\
\bottomrule
\end{tabular}
\caption{Training pipeline (Llama tokens; Qwen: 10.44B, 1.04B). S$k$: model after stage $k$ (S4: App.~\ref{app:beyond}).}
\label{tab:stages}
\end{table}

\paragraph{Cost.} Stages 2 and 3 use 11.2B tokens on Llama-3.2-3B and 11.5B on Qwen; the 1B hybrids use the
same schedule, and the 8B hybrid adds a second 64k stage (+1B tokens). Counting the initialization (at
most 2B), this is under 0.15\% of the 9T tokens Llama-3.2-3B was pretrained on \citep{meta2024llama32} and under
0.04\% of Qwen3's 36T \citep{yang2025qwen3}, on 8 MI355X GPUs per run.

\paragraph{Evaluation.} Our main metric is long-context retrieval on RULER \citep{hsieh2024ruler}: the mean of its
13 tasks in lm-evaluation-harness (lm-eval, \citealp{gao2024lmeval}). All models, baselines included, run in our
harness with 200 samples per task (100 at 256k, in ablations and for the Llama 25\% runs up to 64k). Past their trained length, RoPE models use YaRN with the scaling they were trained with (factor
$L/2048$ for Llama, $L/32\text{k}$ for Qwen; halving or doubling it, or keeping Llama's own RoPE as M1 \citep{wang2025m1} does, scores lower, App.~\ref{app:more}). To check that short-context ability is kept, we report the mean of
nine 0-shot lm-eval tasks (ARC-c/e, HellaSwag, MMLU, OpenBookQA, PIQA, PubMedQA, RACE, WinoGrande) and GSM8K
(8-shot). Beyond RULER, we evaluate on LongBench and HELMET (App.~\ref{app:beyond}) and report confidence intervals
(App.~\ref{app:more}).

\subsection{Removing RoPE during distillation}
\label{sec:removal}

\paragraph{Parameterization.} Each MLA head splits its 128 query--key dimensions into 64 content dimensions
$(q^C, k^C)$ and 64 rotary ones $(q^R, k^R)$. We give every rotary frequency $\theta_i$ a removal factor
$\alpha_i(t) \in [0,1]$ set once per optimizer step $t$, so the logit between positions $n$ and $m$ is
\begin{equation}
\sqrt{d}\,\ell_{nm} = q_n^{C\top} k_m^C + \mu^2\, q_n^{R\top}\, \mathbf{R}_{\alpha(t)}(m{-}n)\, k_m^R,
\label{eq:removal}
\end{equation}
where $\mathbf{R}_{\alpha}(m{-}n)$ rotates pair $i$ by $\alpha_i\theta_i(m-n)$ and $\mu$ is YaRN's attention scale. $\alpha = 1$ is
the teacher's RoPE; $\alpha = 0$ is NoPE. Unlike NoPE variants of MLA that drop the rotary dimensions, the NoPE
model keeps all 128 dimensions, so none of the pretrained query--key signal is discarded, and $\mu$ is held fixed
so the logit scale does not change. At $\alpha = 0$, $k^R$ is a position-independent function of the token, so the
NoPE model has no positional encoding; we then call these 64 dimensions the decoupled key. The GDN layers are untouched.

\paragraph{Schedules.} Five schedules on Llama 7/21 at 25\% of the budget: \emph{hard} ($\alpha = 0$ from step
0); \emph{uniform} ($\alpha_i = 10^{-6u}$ for all $i$, with $u = t/(0.3\,t_{\max})$) and \emph{low-first} (each
frequency annealed in its own quarter of that window, slowest first); \emph{random} (each step runs with
$\alpha = 0$ with probability $\min(u,1)$, otherwise $\alpha = 1$); and \emph{late} ($\alpha = 0$ from 70\% of the
cosine schedule, with no re-warmup), a weaker variant of DroPE's recalibration \citep{gelberg2025drope}.

\paragraph{Results.} Early removal costs at most 1.4 points at the trained length (66.7 to 68.6 against 68.1; short tasks within
0.5; Table~\ref{tab:removal}).
Late removal costs 7.3 points: the remaining 30\% of the budget, at a decaying learning rate, does not recover it.
Past the trained length random removal is best natively (49.1 at 16k against 37.7 to 43.7), and we use it from
here on. But every 8k NoPE arm collapses
by 4$\times$ (10 to 17 points at 32k and 64k, with degenerate text instead of answers), while RoPE + YaRN
keeps 51.4 and 43.6. We find out why in \S\ref{sec:floor} and fix it there.

\begin{table}[t]
\centering\small
\setlength{\tabcolsep}{2.5pt}
\adjustbox{max width=\textwidth}{%
\begin{tabular}{lccccccc}
\toprule
 & 8k & 16k & 32k & 64k & 128k & 256k & short \\
\midrule
\multicolumn{8}{l}{\emph{25\% budget (2.5B tokens) at 8k}} \\
RoPE twin (+ YaRN) & 68.1 & \textbf{62.1} & 51.4 & 43.6 & 32.3 & 18.7 & \textbf{58.6} \\
hard & \textbf{68.6} & 37.7 & 14.6 & 11.3 & 10.6 & 11.6 & 58.1 \\
uniform & 67.8 & 39.5 & 16.4 & 11.9 & 10.0 & 11.5 & 58.2 \\
low-first & 66.7 & 43.2 & 15.1 & 10.2 & 9.9 & 8.9 & 58.4 \\
late & 60.8 & 43.7 & 12.4 & 10.6 & 9.8 & 9.7 & 57.8 \\
random & 67.5 & 49.1 & 16.7 & 12.3 & 11.4 & 11.5 & 58.1 \\
\quad + temperature & 67.5 & 54.8 & 19.0 & 16.6 & 14.6 & 14.7 & 58.1 \\
\quad + memory floor & 67.5 & 58.4 & 51.4 & 45.1 & 35.8 & 23.9 & 58.1 \\
\quad + floor + temperature & 67.5 & 61.5 & \textbf{56.4} & \textbf{51.8} & \textbf{46.1} & \textbf{42.8} & 58.1 \\
DroPE schedule (late) + floor + temp. & 60.8 & 53.5 & 50.3 & 47.0 & 43.3 & 36.6 & 57.8 \\
dense DroPE, our data (2.5B) & 11.0 & 6.9 & 4.1 & 0.6 & 0.4 & 0.6 & 55.6 \\
dense DroPE, its recipe (20B) & 64.9 & 13.2 & 9.5 & 1.7 & 0.3 & 0.0 & 57.0 \\
\midrule
\multicolumn{8}{l}{\emph{full budget (10.2B tokens) at 8k}} \\
NoLo-RoPE (+ YaRN) & \textbf{73.3} & \textbf{67.1} & 56.6 & 48.4 & 33.6 & 17.2 & \textbf{59.8} \\
random & 71.0 & 47.3 & 16.1 & 15.0 & 13.0 & 12.3 & 59.5 \\
\quad + memory floor & 71.0 & 61.1 & 56.1 & 51.8 & 43.2 & 40.7 & 59.5 \\
\quad + floor + temp.\ (NoLo-NoPE) & 71.0 & 64.8 & \textbf{60.9} & \textbf{58.9} & \textbf{54.6} & \textbf{51.8} & 59.5 \\
\bottomrule
\end{tabular}}
\caption{Removing RoPE while upcycling Llama-3.2-3B into 7 MLA + 21 GDN (RULER). The RoPE twin uses YaRN
past 8k. The full-budget rows are the 8k NoLo models of Table~\ref{tab:main}. DroPE \citep{gelberg2025drope}: its
schedule in our hybrid, or applied to dense Llama-3.2-3B (App.~\ref{app:more}).}
\label{tab:removal}
\end{table}

\subsection{Why upcycled NoPE breaks; the memory floor}
\label{sec:floor}

\paragraph{Locating the collapse.} We run each 8k NoPE model on RULER's essay haystack up to 64k (App.~\ref{app:diag}) and compare every
layer's hidden states on the last 1k tokens with the same tokens given only their last 8k as context. The first
layer to diverge is GDN layer~1, \emph{before} any attention layer: cosine 0.69--0.87 at 64k, against 0.99 for the
8k RoPE twin, which first diverges at its first MLA layer, as rotary extrapolation predicts. Then the first MLA
layer loses its attention sink \citep{xiao2024streamingllm,su2026massive}, and the loss on the last 1k tokens rises from 2.75 (8k of context) to 4.9--7.6. Recomputing GDN layers 0--1 on sliding 8k
windows, which is exact because no attention layer precedes them, brings the loss back to 2.92. Thus the collapse starts in the linear layers, not in attention.

\paragraph{Too much memory, measured.} Replaying the gated delta rule exactly (App.~\ref{app:diag}), one early GDN
head puts 47\% of its weight more than $T$ tokens back at 32k. The RoPE twin has the same long-memory heads, from
the initialization, and so does natively pretrained Qwen3.5 (App.~\ref{app:qwen35}). But only the NoPE model
takes position from them: a linear probe reads log position from the
residual stream after GDN layer~0 ($R^2$ 0.89--0.95; embeddings: $-0.06$), and through runs of six attention
layers. Past $T$ this signal is out of distribution, and the GDN states above degrade: their mean effective rank
falls from 9.4 at 8k to 5.3 at 64k in the NoPE model, against 8.9 in its RoPE twin and 9.3 with the floor. This also explains HyLo's failed NoPE ablation
\citep[Table~5]{fashi2026hylo}: nothing limited what its Mamba-2 layers held, as in our unfixed arms.

\paragraph{Memory floor.} GDN updates its state with a per-head scalar decay $e^{g_{t,h}}$, $g_{t,h} < 0$. For a
prompt of length $L > T$, each head $h$ of the GDN layers before the first MLA layer gets
$r_h = T \cdot \mathrm{mean}_t\,|g_{t,h}|$ from the prompt, the number of e-folds of decay it applies over a
trained window. If $r_h < r_{\min}$, its decays are scaled by $r_{\min}/r_h$:
\begin{equation}
g'_{t,h} = g_{t,h}\cdot \max\!\big(1,\ r_{\min}/r_h\big),
\label{eq:floor}
\end{equation}
so no head keeps more than about $T/r_{\min}$ tokens of history. Heads that already forget fast are untouched.
We use $r_{\min} = 4$, chosen on essay perplexity; on six held-out PG19 books \citep{rae2020pg19} it is within
0.001 nats of the best and every value from 2 to 8 is within 0.02. The floor is computed once at prefill, reused
for decoding, and the identity for $L \le T$.

\subsection{Attention temperature}
\label{sec:temp}

The floor shortens only the memory of the early GDN layers; the attention layers
still attend over all $L > T$ tokens, so their softmax spreads over more keys than in training and flattens
\citep{chiang2022overcoming,nakanishi2025ssmax}. We sharpen it by multiplying the logits of a query at position
$n$ (attending to $n$ tokens) by
\begin{equation}
t(n) = \begin{cases} 1, & n \le T,\\ \big(0.1 \ln(n/T) + 1\big)^2, & n > T, \end{cases}
\label{eq:temp}
\end{equation}
This is YaRN's attention scale \citep{peng2024yarn} (squared because YaRN scales both queries and keys) with one
change: YaRN applies a single factor, set by the full length, to every token, whereas we compute it from each
query's own position, so queries inside the trained window keep their logits exactly.

\paragraph{Effect.} Both fixes need no training and lift every 8k NoPE model we test (Table~\ref{tab:removal},
Figure~\ref{fig:floor} in App.~\ref{app:more}). \emph{The floor does most of the work:} it raises the 25\% random arm from 16.7 and 12.3
to 51.4 and 45.1 at 32k and 64k, while every unfixed NoPE arm stays at 9 to 17 points.
\emph{The temperature adds} 3 to 7 points on top up to 64k, 10 to 11 at 128k and 11 to 19 at 256k.
\emph{Together they beat RoPE + YaRN, by more the further the context goes:} the full-budget NoPE hybrid leads by
4.3 and 10.5 points at 32k and 64k (60.9 and 58.9 against 56.6 and 48.4), by 21.0 at 128k, 16$\times$ its trained
length (54.6 against 33.6), and by 34.6 at 256k, 32$\times$ (51.8 against 17.2);
the 25\% model leads by 13.8 and 24.1 at 128k and 256k. \emph{They carry over to longer training:} after the 64k
stage the fixes ($T$ = 64k) lift the NoPE model at 128k from 35.8 to 52.5, and it holds 52.8 at 256k. \emph{They are
specific to NoPE:} on the RoPE twin the floor raises the token loss (3.62 to 3.79). \emph{They hold for any
layout:} with attention at layer~0 or Kimi Linear's uniform 3:1 interleave the NoPE hybrid collapses too, and the
floor (on every GDN layer when none precedes attention) lifts it (App.~\ref{app:more}). \emph{Late removal stays
behind:} with them DroPE's schedule trails random removal by 2.8 to 8.0 points, and dense DroPE, even with its
own recipe and 8$\times$ our tokens, falls from 64.9 at 8k to 13.2 at 16k (App.~\ref{app:more}).

\paragraph{The recipe: Gordian.}
Gordian picks the attention layers with CARVE (\S\ref{sec:layers}), removes RoPE on random steps
in the first 30\% of 8k distillation, adds a short 64k stage, and past the trained length applies the floor and
temperature, which are set by the trained length alone and need no tuning per model or length.

\subsection{CARVE: choosing the attention layers}
\label{sec:layers}

Without RoPE the attention layers do all exact retrieval, so where they sit matters more. Let the student have
$L$ layers, and for a set $S \subseteq \{0,\dots,L{-}1\}$ let $M_S$ be the hybrid that takes decoder layer $\ell$
from the Stage-0 all-MLA model if $\ell \in S$ and from the all-GDN model otherwise.

\paragraph{SMART.} Zebra-Llama's SMART \citep{yang2025zebra} rates each layer in isolation, by how much a single MLA
layer at position $i$ in an otherwise all-SSM model lowers the KL divergence to the teacher on generic text, and
keeps the $N$ best layers under a spacing rule $\mathcal{C}_N$: one layer in each end partition of size
$\lfloor L/N \rfloor$ and near-equal gaps between the rest, because the unconstrained top-$N$ layers cluster and
train worse \citep{yang2025zebra}.

\paragraph{CARVE.} We score layouts, not layers, on what attention must do. On a probe set $D$ of multi-key
retrieval prompts $x$ with answers $a = (a_1,\dots,a_m)$,
\begin{equation}
J(S) = \frac{1}{|D|}\sum_{(x,a)\in D} \frac{1}{m}\sum_{j=1}^{m} \log p_{M_S}\big(a_j \mid x, a_{<j}\big),
\label{eq:smart2}
\end{equation}
and eliminate backwards from all-MLA: $S_L = \{0,\dots,L{-}1\}$ and
\begin{equation}
S_{k-1} = S_k \setminus \big\{\textstyle\arg\max_{\ell \in S_k} J(S_k \setminus \{\ell\})\big\},
\label{eq:greedy}
\end{equation}
until $|S| = N$. $D$ is 300 RULER multi-key prompts (three tasks) at 2k, the length of the Stage-0 models. The
search costs $\sum_{k=N+1}^{L} k = 378$ forward evaluations of $D$ for $L = 28$, $N = 7$, and one run yields nested layouts for every $N$: our 14- and 7-layer sets come from the same run.

\paragraph{Layer 0 stays linear.} No rule forces it, yet every search drops layer 0 early, so every CARVE layout we
train starts with GDN (first attention at layer 1, 2 or 5): NoPE attention there would see embeddings without position
(\S\ref{sec:floor}), and the first GDN layer acts as the positional encoding for the attention above it. Forced to
stay MLA, layer 0 lowers $J$ ($-1.05$ vs $-0.85$) and RULER at 8k (63.6 vs 67.5); removing it again gives the same
score with one attention layer fewer (64.0).

\paragraph{What changes.} CARVE differs from SMART in three ways. (i) \emph{What is scored.} SMART averages the
KL over every token of generic text, most of which the GDN layers already predict well; $J$ scores only answers
that must be retrieved from far back, the job left to attention, even more so without RoPE. (ii) \emph{How layers
interact.} SMART scores each layer alone and adds the scores; backward elimination scores each removal given the
layers that remain, so it detects redundant neighbours and harmful layers: the first removals even
\emph{improve} $J$ over all-MLA (Table~\ref{tab:path}). (iii) \emph{No spacing rule.} The CARVE layouts, Llama
$\{2,5,8,14,15,21,24\}$ and Qwen3 $\{2,9,11,12,16,19,21\}$, contain adjacent layers, which
$\mathcal{C}_N$ forbids; with HyLo's end layers, $\mathcal{C}_N$ admits only evenly spaced layouts
($\{1,5,\dots,25\}$ for 7 layers, $\{0,2,\dots,26\}$ for 14).

\paragraph{Probe results.} At equal $N$ CARVE is far ahead (Appendix~\ref{app:layers}): on Llama with 6 layers,
$J = -0.99$ against $-3.79$ for the SMART layout of Zebra-Llama and HyLo; on Qwen3 with 7, $-0.64$ against
$-5.98$ for HyLo's layout, close to having no attention at all ($-6.21$). Distilled, CARVE beats these layouts
(\S\ref{sec:ablations}) and Kimi Linear's uniform 3:1, by 15.6 at 8k. The choice holds up: other probe sets change at
most one layer, and a search on fully distilled models finds a layout that trains no better (App.~\ref{app:layers}).
The gain is in retrieval, which $J$ scores; on HELMET and LongBench CARVE is level or ahead ($-0.6$ to $+3.5$).
\section{Results}
\label{sec:results}

\begin{table*}[!t]
\centering\small
\setlength{\tabcolsep}{3.4pt}
\renewcommand{\arraystretch}{0.93}
\begin{tabular}{llccc@{\hspace{10pt}}ccccccc}
\toprule
 & & \multicolumn{3}{c}{8k model (S2)} & \multicolumn{7}{c}{final model (ours: S3; 8B: S3b)} \\
\cmidrule(lr){3-5}\cmidrule(lr){6-12}
Base, attention & Model & 8k & 32k & 64k & 8k & 32k & 64k & 128k & 256k & short & GSM8K \\
\midrule
\multicolumn{2}{l}{\emph{Llama-3.2-1B, dense}} & NA & NA & NA & 72.9 & 65.0 & 58.1 & 47.7 & 37.1 & 53.7 & 37.0 \\
\multirow{4}{*}{\quad 25\%} & NoLo-RoPE & \textbf{56.9} & 43.0 & 36.1 & \textbf{56.2} & \textbf{46.4} & \textbf{43.7} & \textbf{37.0} & 22.9 & 52.0 & \textbf{44.3} \\
 & NoLo-NoPE & 53.1 & \textbf{44.5} & \textbf{42.1} & 53.2 & 44.7 & 37.8 & 36.5 & \textbf{36.3} & \textbf{52.2} & 39.8 \\
 & HyLo 4/12 & 53.5 & 41.4 & 30.7 & 53.5 & 44.1 & 39.3 & 33.5 & 26.8 & 50.3 & 32.2 \\
 & Zebra-Llama 4/12$^\dagger$ & 11.6 & 5.0 & 0.1 & 11.6 & 5.0 & 0.1 & 0.1 & 0.2 & 51.1 & 32.1 \\
\cmidrule(l){2-12}
\multirow{4}{*}{\quad 50\%} & NoLo-RoPE & \textbf{61.2} & 46.0 & 34.0 & \textbf{60.9} & 47.0 & \textbf{43.9} & 35.7 & 18.1 & 52.5 & \textbf{45.6} \\
 & NoLo-NoPE & 60.9 & \textbf{52.3} & \textbf{47.5} & 60.6 & \textbf{50.3} & 40.9 & \textbf{42.5} & \textbf{40.4} & \textbf{52.6} & 39.9 \\
 & HyLo 8/8 & 59.5 & 44.0 & 25.5 & 60.7 & 48.0 & 40.8 & 29.1 & 17.7 & 51.1 & 33.6 \\
 & Zebra-Llama 8/8$^\dagger$ & 0.4 & 0.1 & 0.0 & 0.4 & 0.1 & 0.0 & 0.0 & 0.0 & 52.3 & 39.9 \\
\midrule
\multicolumn{2}{l}{\emph{Llama-3.2-3B, dense}} & NA & NA & NA & 86.4 & 77.2 & 73.1 & 68.4 & 61.6 & 60.9 & 62.5 \\
\multirow{4}{*}{\quad 25\%} & NoLo-RoPE & \textbf{73.3} & 56.6 & 48.4 & \textbf{74.4} & \textbf{60.1} & \textbf{53.5} & 45.4 & 39.4 & \textbf{59.4} & \textbf{60.5} \\
 & NoLo-NoPE & 71.0 & \textbf{60.9} & \textbf{58.9} & 72.7 & 60.0 & 52.0 & \textbf{52.5} & \textbf{52.8} & 58.9 & 59.3 \\
 & HyLo 6/22 & 71.4 & 58.3 & 47.3 & 68.7 & 55.6 & 45.1 & 41.5 & 36.0 & 57.2 & 53.5 \\
 & Zebra-Llama 6/22$^\dagger$ & 41.1 & 0.5 & 0.3 & 41.1 & 0.5 & 0.3 & 0.6 & 0.3 & 57.4 & 55.2 \\
\cmidrule(l){2-12}
\multirow{5}{*}{\quad 50\%} & NoLo-RoPE & 76.8 & 61.4 & 51.5 & 76.0 & 64.9 & \textbf{56.6} & 53.7 & 43.5 & \textbf{59.3} & \textbf{62.5} \\
 & NoLo-NoPE & \textbf{77.9} & \textbf{63.0} & \textbf{54.6} & \textbf{77.4} & \textbf{65.8} & 55.0 & \textbf{54.4} & \textbf{51.6} & 58.7 & 62.2 \\
 & HyLo 14/14 & 70.4 & 58.3 & 50.3 & 72.8 & 64.0 & 52.9 & 42.5 & 39.6 & 58.0 & 58.0 \\
 & Zebra-Llama 14/14$^\dagger$ & 30.3 & 6.6 & 2.7 & 30.3 & 6.6 & 2.7 & 0.4 & 0.0 & 58.5 & 61.6 \\
 & Mamba-in-the-Llama$^\ddagger$ & NA & NA & NA & 51.8 & 20.5 & 15.5 & 15.2 & 2.2 & 58.4 & 59.7 \\
\midrule
\multicolumn{2}{l}{\emph{Llama-3.1-8B, dense}} & NA & NA & NA & 93.8 & 85.9 & 84.0 & 76.1 & 71.1 & 67.1 & 73.3 \\
\multirow{3}{*}{\quad 25\%} & NoLo-RoPE & \textbf{83.2} & 67.0 & 58.1 & \textbf{85.1} & \textbf{76.4} & \textbf{69.9} & 63.5 & 57.5 & \textbf{63.7} & \textbf{70.7} \\
 & NoLo-NoPE & 83.0 & \textbf{72.9} & \textbf{65.7} & 83.2 & 75.0 & 67.6 & \textbf{66.3} & \textbf{62.0} & 63.2 & 68.1 \\
 & Zebra-Llama 8/24$^\dagger$ & 44.4 & 3.9 & 0.8 & 44.4 & 3.9 & 0.8 & 0.6 & 0.0 & 62.2 & 65.6 \\
\midrule
\multicolumn{2}{l}{\emph{Qwen3-1.7B (YaRN past 32k), dense}} & NA & NA & NA & 85.6 & 75.2 & 66.2 & 47.6 & 23.5 & 56.2 & 70.7 \\
\multirow{5}{*}{\quad 25\%} & NoLo-RoPE & 68.0 & 38.0 & 20.6 & 69.7 & 48.9 & 37.1 & 26.1 & 17.2 & \textbf{57.8} & 72.5 \\
 & NoLo-NoPE & \textbf{71.3} & \textbf{40.1} & \textbf{29.5} & \textbf{73.4} & \textbf{62.9} & \textbf{52.2} & \textbf{47.8} & \textbf{43.3} & 57.6 & 70.7 \\
 & HyLo 7/21 & 63.5 & 29.8 & 17.7 & 59.6 & 43.6 & 30.7 & 20.2 & 9.2 & 57.1 & 69.7 \\
 & HypeNet 7/21$^\dagger$ & NA & NA & NA & 38.0 & 29.5 & 30.3 & 24.2 & 23.1 & 53.4 & 1.0 \\
 & Jet-Nemotron-2B$^\dagger$ & NA & NA & NA & 71.8 & 45.4 & 14.9 & 7.3 & 3.1 & 53.2 & \textbf{74.2} \\
\cmidrule(l){2-12}
\multirow{3}{*}{\quad 50\%} & NoLo-RoPE & 71.9 & 37.4 & 14.6 & \textbf{73.1} & 54.4 & 45.8 & 35.3 & 17.7 & \textbf{57.9} & \textbf{74.1} \\
 & NoLo-NoPE & \textbf{73.2} & \textbf{56.5} & \textbf{48.7} & 72.8 & \textbf{62.1} & \textbf{50.7} & \textbf{45.4} & \textbf{45.5} & 57.3 & 68.5 \\
 & HyLo 14/14 & 70.3 & 33.5 & 20.6 & 65.1 & 40.4 & 32.4 & 21.1 & 13.3 & 57.5 & 72.7 \\
\midrule
\multicolumn{2}{l}{\emph{Qwen3.5-2B, original (native hybrid)}} & NA & NA & NA & 71.7 & 76.4 & 73.8 & 75.0 & 77.6 & 56.5 & 57.2 \\
\multirow{2}{*}{\quad native} & RoPE twin & 74.1 & 55.2 & 47.5 & 76.1 & 66.0 & 56.8 & 51.5 & 42.7 & \textbf{58.7} & \textbf{74.0} \\
 & NoPE & \textbf{79.6} & \textbf{57.9} & \textbf{52.9} & \textbf{76.3} & \textbf{70.1} & \textbf{63.4} & \textbf{58.5} & \textbf{51.4} & 58.5 & 73.9 \\
\bottomrule
\end{tabular}
\caption{RULER (13-task mean), short-task mean and GSM8K. Past $T$, NoLo-NoPE uses the floor and
temperature and NoLo-RoPE, its twin, YaRN (Qwen3.5: the better of native RoPE and YaRN). Bold: best hybrid per
block; gaps above 3 points are significant. $^\dagger$Released configuration (Zebra-Llama: YaRN past 8k; its one checkpoint is shown in both blocks);
$^\ddagger$50\% attention, no cache, 25 samples. NA: no such checkpoint (no 8k stage).}
\label{tab:main}
\end{table*}

\begin{figure*}[t]
\centering
\includegraphics[width=\textwidth]{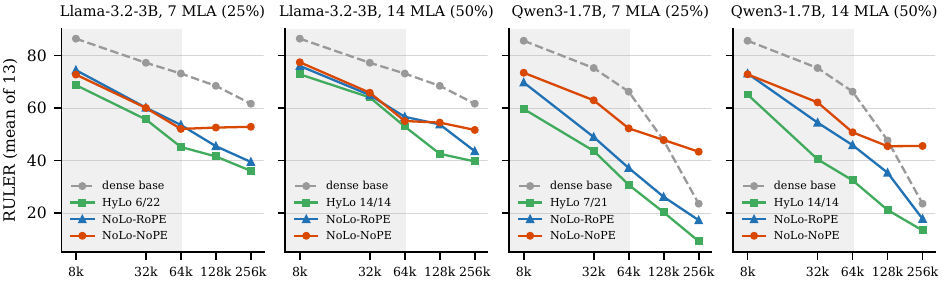}
\caption{RULER of the 64k-trained hybrids (S3; 8B: S3b); shaded: trained window. Past it, NoLo-NoPE uses
the floor and temperature, the others YaRN.}
\label{fig:main}
\end{figure*}

\paragraph{The NoPE hybrid stays close to its RoPE twin in the window and wins at 256k.} NoLo-RoPE, itself one of our models, is a control: we aim to keep its in-window quality and extend past it,
not to beat it everywhere. Inside the trained window, NoPE is
within 2.3 points of its RoPE twin or ahead in every cell on Llama-3.2-3B and Qwen at both ratios and on
Llama-3.1-8B (Table~\ref{tab:main}, Figure~\ref{fig:main}), and short tasks within 0.6 (GSM8K: 0.3 to 5.6 lower). At 1B the RoPE twin leads in five of
six in-window cells, by 3.0 or less except at 25\%, 64k (5.9); at 50\% NoPE leads at 32k, 128k and 256k, and at 256k
it wins at both ratios (36.3 and 40.4 against 22.9 and 18.1). At 8B a second 64k stage narrows the in-window gap from 3.7--4.8 to 1.4--2.3. Past the window the floor and temperature
give NoPE the lead at 256k on every hybrid in Table~\ref{tab:main}: by 13.4 and 8.1 points on
Llama-3.2-3B, 26.1 and 27.8 on Qwen, and 4.5 on Llama-3.1-8B. Given our temperature too, the twins still
trail by 4.5 to 20.8 (App.~\ref{app:more}). From 8k training alone
NoPE leads at 32k and 64k on every layout here (by up to 34.1). At 256k both Qwen NoPE hybrids beat dense Qwen3-1.7B
itself (43.3 and 45.5 against 23.5). The exception is an eighth hybrid, Llama-3.1-8B with 50\% attention
(App.~\ref{app:more}): its RoPE twin leads inside the window (by up to 6.7) and at 128k, and the two tie at 256k.

\paragraph{Against HyLo.} Both of our arms beat HyLo's public 64k checkpoints at every RULER length on every 3B
and 1.7B layout. Inside the window the RoPE twin gains as much (Llama 50\% at 8k: 76.0 and 77.4 against 72.8), so
this gap comes from layer selection and schedule (\S\ref{sec:ablations}). At 1B our 64k NoPE
models are level with HyLo inside the window ($-1.5$ to $+2.3$) and lead by 3.0 to 22.7 points at 128k and 256k.
On GSM8K every 1B and 3B hybrid of ours beats HyLo.

\paragraph{Against other upcycled hybrids.} Zebra-Llama and Mamba-in-the-Llama keep RoPE and fall to 0--7
and 20.5 RULER points by 32k; HypeNet, which also removes RoPE, scores 30.3 at 64k, and Jet-Nemotron-2B \citep{gu2025jetnemotron} (400B
tokens) leads on GSM8K but drops to 14.9 at 64k and 3.1 at 256k (Figure~\ref{fig:method}a).

\paragraph{Natively pretrained hybrids.} We also convert Qwen3.5-2B and 4B \citep{qwen2026qwen35}, pretrained 3:1
GDN hybrids with RoPE on a quarter of the attention dimensions, distilling from Qwen3.5-9B (3.7B tokens) with no
layer conversion (App.~\ref{app:qwen35}). At 2B NoPE leads its twin at every RULER length, 8k to 256k
(Table~\ref{tab:main}); at 4B the two are level (within 1.1 points with YaRN; the twin with our temperature leads
by 3.9 at 128k).

\paragraph{Other linear blocks.} With Mamba-2, KDA or Lightning attention in place of GDN (Llama-3.2-3B 25\%,
App.~\ref{app:blocks}), NoPE leads its twin at 32k by 8.3 with KDA (floor per channel), is level with Mamba-2 and
trails with Lightning ($-3.8$), whose fixed decays carry no position past $T$.

\paragraph{Beyond RULER.} We also run HELMET \citep{yen2025helmet} at 32k--128k (Table~\ref{tab:beyond} in
App.~\ref{app:beyond}, with LongBench and more). Our NoPE
hybrids beat HyLo at every length, by 2.6 to 14.1 points; on Llama this margin includes our key--value stage, which HyLo lacks; without it NoPE leads HyLo on Llama only
at 128k at 25\% (App.~\ref{app:beyond}). Against their RoPE twins they lead in five of six
cells on Qwen, by up to 6.0 points, at 8B 25\% are within a point at 32k and 64k and 3.1 ahead at 128k, and
at 8B 50\% trail by 1.0 to 2.4; on
Llama-3.2-3B the RoPE twin leads in five of six, by 1.1 to 4.4 (significantly only at 50\%, 32k and 64k; App.~\ref{app:more}).
Averaged over the five pairs, NoPE's gap to its twin goes from $-0.9$ at 32k to $+0.6$ at 64k and $+1.8$ at 128k.

\paragraph{Inference cost.} NoLo decodes 2.1--2.5$\times$ faster than its dense base at 32k and 3.0$\times$ at
256k, prefills 256k tokens 2.2--2.8$\times$ faster, and keeps 2.7--3.6\% of the KV cache
(Table~\ref{tab:efficiency}, App.~\ref{app:train}).

\subsection{Ablations}
\label{sec:ablations}

\paragraph{Layer selection or schedule?} Crossing HyLo's layers and schedule with ours (Appendix~\ref{app:more}), CARVE adds 8 to 11 RULER points on Qwen and 3.3 to 8.5 at
8B, while on Llama-3.2-3B our schedule matters more (3 to 8 points).

\paragraph{Shorten memory, do not lengthen it.} The floor on the GDN layers before the first MLA layer beats the
floor on every GDN layer and Stuffed Mamba's uniform ``forget more'' \citep{chen2024stuffed}, which also damages
the fast, local heads; the decay stretch of \S\ref{sec:pretrain} hurts (App.~\ref{app:more}).

\section{Pretraining hybrids without RoPE}
\label{sec:pretrain}

To ask whether a hybrid needs RoPE at all, we pretrain 3B hybrids from scratch, with 21 Kimi Delta Attention (KDA)
and 7 MLA layers (the Kimi Linear layout, \citealp{kimi2025linear}), on 104.5B FineWeb-Edu tokens
\citep{penedo2024fineweb}: 70B at 4k, then six stages that grow the context to 128k on fresh tokens. A token-matched RoPE twin uses decoupled rotary MLA, stabilized
with QK-norm and logit clipping (Appendix~\ref{app:pretrain}).

\paragraph{Inside the window NoPE is better.} At its own trained length $T$ NoPE beats the RoPE twin at every
stage, by 6.0 to 11.0 RULER points (Appendix~\ref{app:pretrain}, Figure~\ref{fig:pretrain}), and leads in all 24
stage--length cells up to $T$; on eight 0-shot lm-eval tasks the two are within 1 point. Every MLA head is
global (at most 77\% of its non-sink mass within $T/16$ tokens): locality lives in the linear layers, the
reverse of Griffin \citep{de2024griffin}.

\paragraph{Past the window the linear layers fail the other way.} Native NoPE keeps 46--78\% of its score at 2$\times T$
and collapses beyond, because the slowest KDA channels forget too soon, where the upcycled GDN layers of
\S\ref{sec:floor} remember too long. The temperature plus a decay stretch on the long-memory channels lifts native
NoPE by 16.0 points on average at 2$\times$ and 4$\times T$ and beats RoPE + YaRN in all 14
settings, by 12.9 points on average (Table~\ref{tab:grid}). Kimi Linear's far larger NoPE hybrid needs no such fix
at 128k, past its 32k training length \citep{kimi2025linear}; ours do (App.~\ref{app:kimi}).

\section{Conclusion}

Hybrids can drop RoPE. Gordian removes it early in upcycling, fixes the failure in
the linear layers that give attention its position with a training-free memory floor and temperature, and places
attention with CARVE. Its NoPE hybrids match or beat their RoPE twins at 256k on all eight upcycled GDN hybrids and
on Qwen3.5-2B, are level at 4B except at 128k, and keep 3\% of the dense KV cache, when their linear layers carry position past
the window.

\section*{Limitations}
\label{sec:limits}

\textbf{Gap to the base model.} Like other upcycled hybrids, ours trail their dense bases: the best Llama hybrid is
9 to 17 RULER points below Llama-3.2-3B-Instruct, mostly on the hardest retrieval, and the Qwen3.5 students trail
the originals, trained to 262k, by 6 to 26 points from 32k to 256k.
\textbf{Where NoPE trails.} GSM8K is 0.3 to 5.7 points below the RoPE twin in every pair. NoPE does not always lead: at 8B with 50\% attention and
at Qwen3.5-4B its twin leads or ties, and with Mamba-2 and Lightning attention (3B, up to 32k) NoPE is level or
behind (App.~\ref{app:more}, \ref{app:qwen35}, \ref{app:blocks}). We do not fully understand these cases.
\textbf{Mechanism.} Interventions and direct measurements of GDN memory support our diagnosis, but we do not
isolate the full causal path.
\textbf{Cache.} The NoPE models keep MLA's 64-dimensional decoupled key, unrotated (20 to 33\% of the attention
cache); removing it needs training (App.~\ref{app:more}).
\textbf{Baselines and protocol.} We extend the RoPE twins with YaRN and a few alternatives, but not with
Self-Extend \citep{jin2024selfextend} or dual chunk attention \citep{an2024dca}. $r_{\min}$ was chosen on essays, the genre of RULER's haystack
(held-out PG19 books confirm it), and speed is measured with HF \texttt{generate}.

\bibliographystyle{plainnat}
\bibliography{references}

\appendix

\section{Training details}
\label{app:train}

\paragraph{Initialization.} The student starts from HyLo-style layer-wise distilled all-MLA and all-GDN versions
of each base model, trained on 20\% of one SFT source at 2k. Llama: MLA query rank 1536, key--value rank 128, 64
content + 64 rotary query--key dimensions, value 128, 24 heads; GDN 9 heads of 256. Qwen: query rank 1344,
key--value rank 256, 16 heads; GDN 6 heads of 256. Llama-3.1-8B: query rank 2048, key--value rank 160, 64 + 64
query--key dimensions, value 128; GDN 12 heads of 256. The Llama MLA initialization is trained at 2k with Llama's RoPE base and no scaling, and Stage 2 extends it with
YaRN $\times$4 to 8k;
the Qwen MLA initialization keeps Qwen3's RoPE (base $10^6$, 32k native).

\paragraph{From GQA to MLA.} Each MLA layer is initialized from the teacher layer's grouped-query attention
by truncated SVD, as in X-EcoMLA and HyLo \citep[App.~A.2]{fashi2026hylo}. The query projection $W^Q$ is factored
at the query rank; its left factor gives each head's 64 content and 64 rotary query dimensions (the first and last
64 of the head's 128). For keys and values, $W^K$ and $W^V$ are first expanded to all query heads by replicating
each key--value group, then factored jointly at the key--value rank: the right factor becomes the latent
down-projection, and the left factor, restricted to the first 64 dimensions of each key head and to the value
head, the up-projection. MLA has a single rotary key shared by all heads, so $W^{KR}$ is taken from the
last 64 rows of the head-averaged $W^K$. The teacher rotates dimension $i$ of a head with dimension $i+64$,
whereas MLA rotates adjacent pairs of its 64 rotary dimensions, so at initialization neither half carries the
teacher's rotation: decoupled RoPE is relearned in the layer-wise distillation, not inherited. For NoPE this
means the rotary dimensions hold no pretrained rotary structure for removal to undo, only what that 2k
distillation put there. Removing RoPE at the first Stage-2 step (\emph{hard}) matches the RoPE twin at 8k (68.6 against
68.1, Table~\ref{tab:removal}), so the 64 rotary dimensions are reused as content within the budget. We do not
test a NoPE-specific initialization, such as layer-wise distillation without RoPE.

\paragraph{Layer-wise distillation.} The initialization follows HyLo's Enhanced-ILD: every student layer receives
the \emph{teacher's} hidden state as input (teacher forcing) and is trained to match the teacher layer's
output and token-mixer output (sum of $L_2$ distances over layers), at 2k. Layers are thus trained independently
as stand-ins for the same teacher layer, which is what allows CARVE to exchange any MLA layer for its GDN
counterpart (\S\ref{sec:layers}).

\paragraph{Distillation.} KL to the teacher's logits (Llama-3.1-8B-Instruct or Qwen3-8B), no cross-entropy, cosine
schedule, 16 sequences of 8k per step: 77,746 steps for Llama, 79,642 for Qwen (10.2B and 10.4B tokens), learning
rate $4\cdot10^{-5}$ (Llama) and $6\cdot10^{-5}$ (Qwen); the 25\% budget uses 19,448 steps. The 64k stage continues
from the final 8k checkpoint on the last 10\% of the shuffled mix, repacked at 64k; these tokens were already seen
at 8k, so the stage adds length, not data (1,942 and 1,992 steps of 8 $\times$ 64k,
half the 8k learning rate). At 8B both arms then take a second 64k stage from the merged 64k model, identical but
on the preceding 10\% of the mix (1,947 steps, 1.0B tokens). The RoPE twin uses YaRN $\times$32 from 2k (Llama) or $\times$2 from 32k (Qwen) there,
as HyLo does; the teacher runs natively. The NoPE models keep YaRN's constant attention scale. Each run uses 8
MI355X GPUs; 64k stages use activation checkpointing.

\paragraph{Removal schedules.} The random schedule seeds its per-step draw by the step, so every rank removes RoPE
on the same steps. The distillation losses of the four early-removal arms are within 0.0013 of each other from
48\% of training on.

\paragraph{Dense references.} Dense Llama runs natively to 128k and with its llama3 RoPE scaling doubled (factor
64 at 1B and 3B, 16 at 8B) at 256k; dense Qwen3 uses YaRN $\times$2 at 64k and $\times$4 at 128k and 256k.
Zebra-Llama runs with its released YaRN past 8k ($\times$32 at 1B and 3B, $\times$8 at 8B). HyLo's public 64k checkpoints
run with the same loader and settings, natively up to 64k and with the YaRN scaling they were trained with past it;
on RULER at 8k--64k they are within 1.8 points of HyLo's published scores, and on GSM8K 0.9 to 3.6 lower.

\paragraph{Inference measurement.} Decode is timed over 256 new tokens (128 at batch 16, where
Table~\ref{tab:efficiency} compares total decode throughput). The hybrid cache in
Table~\ref{tab:efficiency} is the MLA latent cache (key--value rank 128 at 3B and 160 at 8B plus the 64 shared
key dimensions, per token and attention layer) plus the constant GDN state; the dense cache
is the measured GQA KV cache.

\begin{table}[h]
\centering\small
\setlength{\tabcolsep}{3.5pt}
\adjustbox{max width=\textwidth}{%
\begin{tabular}{lcccccc}
\toprule
 & \multicolumn{2}{c}{KV cache (\%)} & prefill & \multicolumn{2}{c}{decode} & batch 16 \\
\cmidrule(lr){2-3}\cmidrule(lr){4-4}\cmidrule(lr){5-6}\cmidrule(lr){7-7}
Model & 128k & 256k & 256k & 32k & 256k & 32k \\
\midrule
NoLo 3B, 25\% & 3.0 & 2.7 & 2.8$\times$ & 2.5$\times$ & 3.0$\times$ & 1.6$\times$ \\
NoLo 8B, 25\% & 3.6 & 3.2 & 2.2$\times$ & 2.1$\times$ & 3.0$\times$ & 2.0$\times$ \\
\bottomrule
\end{tabular}}
\caption{Inference cost relative to the dense base (Llama-3.2-3B- and Llama-3.1-8B-Instruct) on the same MI355X
GPU (bf16, HF \texttt{generate}, batch 1 unless noted): KV cache as a share of the dense cache, and speedups in
prefill time, decode speed and batch-16 decode throughput. Dense cache measured; hybrid cache calculated as the MLA
latent cache that absorbed MLA inference stores \citep{deepseek2024v2} plus the measured GDN state.}
\label{tab:efficiency}
\end{table}

\paragraph{Artifacts and licenses.} We use Llama-3.2-1B-Instruct, Llama-3.2-3B-Instruct and Llama-3.1-8B-Instruct
under the Llama 3.2 and 3.1 Community Licenses, Qwen3-1.7B, Qwen3-8B and Qwen3.5-2B, 4B and 9B under Apache 2.0, FineWeb-Edu under ODC-By 1.0, PG19 under
Apache 2.0, and HyLo's public checkpoints and SFT mix, RULER, LongBench, HELMET, InfiniteBench and lm-evaluation-harness under their
released licenses, all for research as intended. All data is English. Released models will follow the licenses of
their base models.

\section{CARVE details}
\label{app:layers}

We swap whole decoder layers between the all-MLA and all-GDN initializations and score teacher-forced multi-key
needle retrieval at 2k (100 samples each of three RULER multi-key tasks; Eq.~\ref{eq:smart2}), dropping one MLA
layer at a time and keeping the drop that hurts least (Eq.~\ref{eq:greedy}; Table~\ref{tab:path}). We score at 2k because the all-MLA
initializations were trained at 2k; at 8k they extrapolate and the objective falls to $-3$ to $-5$ even for
all-MLA. Multi-key 3 (UUID keys and values) has 0 exact match for every layout at 2k: a UUID spans many tokens
that must all be right. $J$ scores answer log-probabilities, however, and on these multi-key 3 still separates
layouts as much as multi-key 1 and 2 do (Llama-3.2-3B: $-0.41$ per token for all-MLA, $-0.72$ for the CARVE
7-layer set, $-4.86$ for SMART's 6-layer set, $-6.59$ with no attention), so it adds a graded signal on
UUID retrieval, the hardest retrieval in RULER, even where exact match cannot.

\paragraph{Why the Stage-0 models.} CARVE needs every layer in both forms. Because the layer-wise distillation
trains each layer on the teacher's input (App.~\ref{app:train}), every Stage-0 MLA and GDN layer stands in for the
same teacher layer, and any mixture $M_S$ is a valid approximation of the teacher. After Stage 2 the layers
have adapted to one another and to one layout, and the hybrid has no distilled MLA layer at its GDN positions or
GDN layer at its MLA positions, so other layouts cannot be scored without distilling an all-MLA and an all-GDN
model end to end, which we test below. The Stage-0 gap does carry over where it is large: on Qwen, where CARVE's $J$ is far
ahead of HyLo's layout ($-0.64$ against $-5.98$), the distilled CARVE models lead by 8 to 11 RULER points
(Table~\ref{tab:ablate}).

\paragraph{Searching distilled models.} We distill an all-MLA and an all-GDN Llama-3.2-3B end to end with the
hybrid's recipe (25\% budget, 8k) and rerun CARVE on them. The 7-layer layout becomes $\{1,2,8,12,20,21,24\}$,
sharing 4 layers (2, 8, 21, 24) with the Stage-0 one; the elimination orders agree moderately (Kendall $\tau$
0.39, Spearman 0.54). The ranking thus shifts after full distillation, although the separately distilled models no
longer take the same inputs, so swapping their layers mixes representations. A NoPE hybrid trained on this layout
with the same initialization, data and budget is no better (Table~\ref{tab:s2dist}): 3.8 to 4.0 points lower in
the window, at the edge of the noise (about $\pm$3 to 4 points at 100 samples per task), within noise with the
floor and temperature, and level on short tasks (MMLU 49.6 against 49.8). Searching distilled models costs two
full distillations and does not pay off, so we search the Stage-0 models.

\begin{table}[h]
\centering\small
\setlength{\tabcolsep}{2.5pt}
\adjustbox{max width=\textwidth}{%
\begin{tabular}{lccccccc}
\toprule
 & \multicolumn{3}{c}{native} & \multicolumn{4}{c}{floor + temperature} \\
\cmidrule(lr){2-4}\cmidrule(lr){5-8}
Layout searched on & 8k & 16k & 32k & 16k & 32k & 64k & 128k \\
\midrule
Stage-0 models (ours) & \textbf{67.5} & \textbf{49.1} & \textbf{16.7} & 61.5 & \textbf{56.4} & \textbf{51.8} & \textbf{46.1} \\
distilled models & 63.7 & 45.1 & 15.2 & \textbf{61.9} & 54.0 & 50.5 & 44.4 \\
\bottomrule
\end{tabular}}
\caption{NoPE hybrids (Llama-3.2-3B, 7 MLA + 21 GDN, 25\% budget at 8k) on the CARVE layout searched on the
Stage-0 models or on end-to-end distilled all-MLA and all-GDN models (RULER, 100 samples per task).}
\label{tab:s2dist}
\end{table}

\paragraph{Other probe sets.} Without multi-key 3 the search returns the same 7- and 6-layer layouts. With
multi-key 3's UUIDs shortened to 8 hex digits it swaps one layer at 7 ($\{1,2,5,8,14,21,24\}$) and none at 6.
Multi-key 3 is thus not what drives the selection.

\paragraph{Attention at layer 0.} Every search drops layer 0 early. Forcing it to stay MLA gives
$\{0,2,5,8,14,21,24\}$ with $J = -1.05$ against $-0.85$ for CARVE's 7 layers; trained, it is 3.9 points below
CARVE at 8k, and removing layer 0 again ($\{2,5,8,14,21,24\}$, CARVE's own 6-layer set) scores the same with one
attention layer fewer (Table~\ref{tab:layouts}).

\begin{table}[h]
\centering\small
\setlength{\tabcolsep}{3pt}
\begin{tabular}{rlccc}
\toprule
$N$ & dropped at this step & mk2 & mk1 & $J$ \\
\midrule
28 & --- & 27 & 76 & $-0.44$ \\
21 & 9, 3, 6, 16, 17, 25, 27 & 80 & 79 & $-0.33$ \\
14 & 0, 19, 20, 26, 7, 18, 23 & 72 & 68 & $-0.40$ \\
10 & 4, 22, 10, 13 & 64 & 65 & $-0.57$ \\
8 & 11, 12 & 46 & 65 & $-0.74$ \\
7 & 1 & 41 & 58 & $-0.85$ \\
6 & 15 & 30 & 50 & $-0.99$ \\
4 & 21, 2 & 7 & 38 & $-1.60$ \\
\bottomrule
\end{tabular}
\caption{CARVE elimination path on Llama-3.2-3B (exact match on multi-key 1 and 2, \%).}
\label{tab:path}
\end{table}

At the last step to 7 layers, dropping layer 14 instead of layer 1 would give $-2.35$ instead of $-0.85$: layer
14 is the critical retrieval layer. The 14-layer sets are 1, 2, 4, 5, 8, 10, 11, 12, 13, 14, 15, 21, 22, 24
(Llama) and 2, 3, 6, 9, 10, 11, 12, 13, 15, 16, 19, 20, 21, 24 (Qwen3); each contains the 7-layer set.
Table~\ref{tab:layers} compares the resulting layouts with SMART's and with even spacing.

\begin{table}[h]
\centering\small
\setlength{\tabcolsep}{3pt}
\begin{tabular}{lcc}
\toprule
Layout & $J$ & mk1 / mk2 \\
\midrule
\multicolumn{3}{l}{\emph{Llama-3.2-3B}} \\
CARVE 7: $\{2,5,8,14,15,21,24\}$ & $-0.85$ & 58 / 41 \\
CARVE 6: $\{2,5,8,14,21,24\}$ & $-0.99$ & 50 / 30 \\
SMART 6: $\{0,5,10,16,21,26\}$ & $-3.79$ & 25 / 5 \\
7 evenly spaced from layer 0 & $-2.97$ & 23 / 5 \\
7 evenly spaced from layer 1 & $-4.65$ & 13 / 0 \\
no attention & $-5.60$ & 9 / 0 \\
\midrule
\multicolumn{3}{l}{\emph{Qwen3-1.7B}} \\
all 28 MLA & $-0.40$ & 100 / 79 \\
CARVE 14 & $-0.31$ & 93 / 75 \\
CARVE 7: $\{2,9,11,12,16,19,21\}$ & $-0.64$ & 56 / 52 \\
7 evenly spaced from layer 0 & $-2.08$ & 24 / 0 \\
HyLo 7: $\{1,5,9,\dots,25\}$ & $-5.98$ & 0 / 0 \\
no attention & $-6.21$ & 0 / 0 \\
\bottomrule
\end{tabular}
\caption{CARVE's objective (Eq.~\ref{eq:smart2}) for candidate attention layouts at 2k (exact match on
multi-key 1 and 2, \%). The SMART layout is the one Zebra-Llama and HyLo use for 6 of 28 layers.}
\label{tab:layers}
\end{table}

\paragraph{SMART's admissible layouts.} SMART takes the first and last MLA layers $L_1, L_N$ from the end
partitions and requires every gap between consecutive MLA layers to lie between
$\lfloor (L_N - L_1 - N + 1)/(N-1) \rfloor$ and $\lceil (L_N - L_1 - N + 1)/(N-1) \rceil$ layers
\citep{yang2025zebra}. With $L_1 = 1$, $L_N = 25$ and $N = 7$ both bounds are 3, which leaves only
$\{1,5,\dots,25\}$; with $L_1 = 0$, $L_N = 26$ and $N = 14$ both are 1, which leaves only $\{0,2,\dots,26\}$; and
$\{0,5,10,16,21,26\}$ ($N = 6$) has gaps of 4 and 5, inside the bounds 4 and 5.

\section{Diagnosis details}
\label{app:diag}

We run each checkpoint on Paul Graham essays (RULER's haystack) at 8k--64k and compare the hidden states of the
last 1,024 tokens, layer by layer, with the same tokens run with only their last 8k tokens as context. For the 8k
NoPE models (random, hard, random at full budget), layer~0 stays at cosine 0.99 and layer~1 (GDN) drops to
0.94/0.90/0.87 at 24k and 0.87/0.78/0.69 at 64k; the 8k RoPE twin stays at 0.99 there and first diverges at its first
MLA layer. In the first MLA layer of NoPE random, attention entropy over the last 128 queries (normalized by
$\ln n$) rises from 0.23 at 8k to 0.77 at 64k and the mass on the first four tokens falls from 0.81 to 0.03; the
64k-trained NoPE model keeps 0.61. Recomputing layers 0--1 on sliding 8k windows brings the 64k token loss of random
from 4.90 to 2.92 (8k context: 2.75); the floor with $r_{\min}=4$ on those layers gives 2.84, with $r_{\min}=1$ 3.16,
and $r_{\min}=2$ on every GDN layer 2.85 (hard: 7.64 to 2.83; full budget: 5.67 to 2.78). After the 64k stage, at
128k with $T$ = 64k the floor brings the loss from 2.65 to 2.52 (64k context: 2.50). On held-out PG19 books
(Table~\ref{tab:pg19}) the floor recovers all but 0.03--0.06 nats of the 8k-context loss.

\begin{table}[h]
\centering\small
\setlength{\tabcolsep}{3pt}
\adjustbox{max width=\textwidth}{%
\begin{tabular}{lccccc}
\toprule
 & 8k ctx & native & floor 4 & forget-more $\times$8 & floor 4, all \\
\midrule
random 25\% & 2.635 & 5.116 & \textbf{2.683} & 2.872 & \textbf{2.683} \\
hard 25\% & 2.631 & 7.262 & \textbf{2.691} & 2.855 & \textbf{2.691} \\
random full & 2.585 & 5.473 & 2.616 & 2.850 & \textbf{2.615} \\
\bottomrule
\end{tabular}}
\caption{Loss on the last 1k tokens at 64k, mean over six held-out PG19 books. ``8k ctx'': the same tokens with
only 8k of context. Floor and forget-more act on the GDN layers before the first MLA layer unless marked ``all''.}
\label{tab:pg19}
\end{table}

\paragraph{GDN memory, measured.} For every GDN head we replay the gated delta rule exactly in fp32 from the
queries, keys, gates and $\beta$ the kernel receives (output within 0.6\% of the kernel's). This gives each head's
token-to-token weights $A_{ij}$, including the delta rule's erasure, and the final recurrent state. On the essay
haystack with $T$ = 8k (25\% Llama NoPE model and its RoPE twin), one head before the first MLA layer puts 47\% of its
weight more than $T$ tokens back at 32k (mean over those 18 heads: 4.8\%); the floor cuts this to 1.6\% (mean
0.1\%). The RoPE twin (48\%) and the Stage-0 GDN model (41\%) have the same long-memory heads, so they come from the
initialization, not from NoPE training. The early layers' own states also look alike in both models (norm 1.5--1.7,
effective rank about 13). The difference is downstream (Table~\ref{tab:gdnstate}): past $T$ only the NoPE model's
GDN states lose effective rank across the network, and the floor on the early layers alone prevents it. This
matches the floor's effect on the token loss, which it lowers for NoPE and raises for the RoPE twin (3.62 to 3.79).
The sliding-window recomputation above is an intervention on the early layers; these measurements show what
changes past $T$ and what the floor restores, but do not isolate the full causal path.

\begin{table}[h]
\centering\small
\setlength{\tabcolsep}{4pt}
\begin{tabular}{lcccc}
\toprule
 & 8k & 16k & 32k & 64k \\
\midrule
NoPE & 9.4 & 8.3 & 5.9 & 5.3 \\
NoPE + floor & 9.4 & 9.2 & 8.7 & 9.3 \\
RoPE twin & 9.4 & 9.6 & 9.2 & 8.9 \\
\midrule
state norm, NoPE & 4.7 & 4.4 & 3.7 & 3.6 \\
state norm, NoPE + floor & 4.7 & 5.0 & 5.1 & 5.4 \\
state norm, RoPE twin & 4.6 & 5.0 & 5.2 & 5.2 \\
\bottomrule
\end{tabular}
\caption{Effective rank and norm of the final GDN state, mean over all GDN layers (25\% Llama hybrids, $T$ = 8k,
essay haystack). The floor is the identity at 8k.}
\label{tab:gdnstate}
\end{table}

\paragraph{Position probes.} Ridge probes read $\log$ position and recency (tokens since the last paragraph break)
from the residual stream entering each layer (6 training and 2 held-out essays, 512 positions each;
Table~\ref{tab:probes}). Position is absent from the embeddings and appears after GDN layer~0, which writes more
of it in the NoPE models than in their RoPE twins. In the 50\% layout, where layers 10--15 form a run of six MLA
layers, $R^2$ goes from 0.94 to 0.86 across the run (RoPE twin: 0.87 to 0.81): position is inherited through
the residual stream, with a small decline that is not specific to NoPE; recency stays at 0.65--0.72. At 32k
position is still decodable ($R^2$ 0.87--0.97 from layer 1 to 27). The floor lowers it just after GDN layer~0
(0.91 to 0.69) and raises the probe error past $T$ at the first MLA layer (mean absolute error in $\log$ position
0.32 to 0.83) while RULER improves: it removes the out-of-distribution absolute position past $T$.

\begin{table}[h]
\centering\small
\setlength{\tabcolsep}{2.5pt}
\adjustbox{max width=\textwidth}{%
\begin{tabular}{lccccccc}
\toprule
Layer input & emb. & GDN 0 & 1st MLA & 10 & 13 & 16 & 27 \\
\midrule
25\% NoPE & $-0.06$ & 0.89 & 0.94 & 0.92 & 0.90 & 0.85 & 0.81 \\
25\% RoPE twin & $-0.06$ & 0.83 & 0.90 & 0.87 & 0.87 & 0.83 & 0.72 \\
50\% NoPE & $-0.06$ & 0.95 & 0.95 & 0.94 & 0.92 & 0.86 & 0.78 \\
50\% RoPE twin & $-0.06$ & 0.84 & 0.84 & 0.87 & 0.87 & 0.81 & 0.72 \\
\bottomrule
\end{tabular}}
\caption{Held-out $R^2$ of a linear probe for $\log$ position (8k Llama hybrids, 8k essays). ``GDN 0'': after
layer 0. In the 50\% layout the first MLA layer is layer 1.}
\label{tab:probes}
\end{table}

\paragraph{Room for improvement.} The floor acts on whole GDN layers before the first attention layer; finer,
per-head control of GDN memory past $T$ leaves room for further gains.

\section{More ablations}
\label{app:more}

\begin{figure}[h]
\centering
\includegraphics[width=0.6\textwidth]{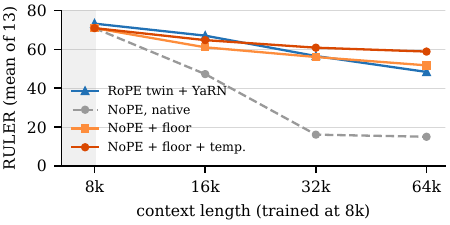}
\caption{The memory floor and attention temperature on the full-budget Llama-3.2-3B 7/21 NoPE hybrid trained at
8k (S2; RULER, 100 samples per task; Table~\ref{tab:removal}). Both are training-free and inactive inside the
window (shaded).}
\label{fig:floor}
\end{figure}

\paragraph{Other ways to change GDN memory.} We compare the floor with other ways to change GDN memory on the
full-budget model with the temperature (RULER at 32k / 64k). The floor on the GDN layers before the first MLA
layer is best (60.9 / 58.9); on every GDN layer it gives 59.4 / 57.0. Stuffed Mamba's uniform ``forget more''
\citep{chen2024stuffed}, which speeds up the decay of every head on the same layers ($\times$8, its best setting
on held-out perplexity), gives 59.0 / 55.3 and is 0.16 to 0.23 nats worse on PG19: it also damages the fast,
local heads that the floor leaves alone. Lengthening memory instead, with the decay stretch that helps pretrained
hybrids (\S\ref{sec:pretrain}), hurts: 43.2 against 49.1 natively at 16k, and 25.1 against 43.6 at 64k for the
RoPE twin with YaRN.

\begin{table}[h]
\centering\small
\setlength{\tabcolsep}{3pt}
\adjustbox{max width=\textwidth}{%
\begin{tabular}{lllccccc}
\toprule
Base & Layers & Schedule & 8k & 32k & 64k & 128k & short \\
\midrule
\multirow{4}{*}{Qwen 7/21} & CARVE & ours & \textbf{63.5} & 44.2 & \textbf{35.8} & 19.3 & \textbf{56.8} \\
 & HyLo & ours & 53.6 & 37.9 & 27.1 & 12.4 & 56.5 \\
 & CARVE & HyLo & 61.1 & \textbf{44.4} & 34.0 & \textbf{22.3} & 55.6 \\
 & HyLo & HyLo & 51.5 & 34.5 & 21.8 & 13.0 & 55.6 \\
\midrule
\multirow{4}{*}{Llama 14/14} & CARVE & ours & \textbf{70.5} & \textbf{57.7} & 49.8 & \textbf{46.8} & \textbf{58.1} \\
 & HyLo & ours & 64.7 & 53.7 & \textbf{51.7} & 45.4 & \textbf{58.1} \\
 & CARVE & HyLo & 60.9 & 51.1 & 47.1 & 44.5 & 55.2 \\
 & HyLo & HyLo & 58.4 & 51.7 & 46.5 & 41.7 & 55.1 \\
\midrule
\multirow{2}{*}{Llama-1B 4/12} & CARVE & ours & \textbf{50.1} & \textbf{42.3} & \textbf{37.6} & 28.3 & \textbf{51.1} \\
 & SMART & ours & 48.4 & 41.6 & 36.5 & \textbf{31.9} & 50.8 \\
\midrule
\multirow{2}{*}{Llama-1B 8/8} & CARVE & ours & 55.7 & \textbf{44.1} & 37.3 & \textbf{23.2} & 51.2 \\
 & SMART & ours & \textbf{56.7} & \textbf{44.1} & \textbf{37.5} & 20.9 & \textbf{51.6} \\
\midrule
\multirow{2}{*}{Llama-8B 8/24} & CARVE & ours & \textbf{73.7} & \textbf{63.6} & \textbf{57.7} & \textbf{53.6} & \textbf{62.6} \\
 & SMART & ours & 68.1 & 55.1 & 54.4 & 48.1 & 62.0 \\
\bottomrule
\end{tabular}}
\caption{RoPE hybrids at 25\% of the data: CARVE or HyLo's evenly spaced attention layers, crossed with our
or HyLo's schedule (RULER; 128k with YaRN). At 1B and 8B, SMART is the layout of HyLo's and Zebra-Llama's public
checkpoints.}
\label{tab:ablate}
\end{table}

\paragraph{Layer selection or schedule?} Our RoPE twins differ from HyLo in the attention layers and the
schedule (ours: 8k, then a short 64k stage with the teacher at its native RoPE on Llama; HyLo's: all at 64k with
YaRN from the first step, $\times$2 from 32k on Qwen and $\times$32 from 2k on Llama). We cross the two on RoPE
models at 25\% of the data with HyLo's initialization, teacher, data and MLA sizes (Table~\ref{tab:ablate}).
Averaged over the other factor, on Qwen CARVE adds 9.8, 8.1, 10.5 and 8.1 points at 8k--128k and our schedule
2.3, 1.6, 3.6 and $-1.8$; the gain is in multi-key retrieval (8k: 73--85 against 32--57), which
Eq.~\ref{eq:smart2} scores. On Llama the schedule dominates (8.0, 4.3, 4.0 and 3.0, against 4.2, 1.7, $-0.7$
and 2.1 for the layers): HyLo rescales a 2k window 32-fold from the first step, even in a teacher that handles
128k natively.

\paragraph{Layer selection at 8B and 1B.} Against SMART, the layouts of HyLo's and Zebra-Llama's public
checkpoints (RoPE models, our schedule), CARVE adds 5.6, 8.5, 3.3 and 5.5 points at 8k--128k with 8 attention
layers of 32. With 4 or 8 of 16 the two are within 1.7 points inside the window and split at 128k ($-3.6$ and
$+2.3$), so at 1B our lead over HyLo past the window comes from the schedule and
from removing RoPE.

\paragraph{Llama-3.1-8B with 50\% attention.} We also train an 8B pair with 16 MLA and 16 GDN layers (CARVE
layout, same recipe and second 64k stage as the 8B 25\% pair; Table~\ref{tab:8b50}). It is the one hybrid where
NoPE does not pull ahead past the window. From 8k training NoPE is level (within 1 point at 8k and 32k, 2.2 ahead
at 64k). After the 64k stages the RoPE twin leads inside the window (by 0.6 to 6.7 points, most at 64k, from
multi-key 3 and multi-value retrieval) and at 128k (by 4.8); at 256k the two tie (60.9 against 60.2). Short tasks
are level (63.2 against 63.3), but GSM8K is 5.2 lower. After the synthetic key--value stage of App.~\ref{app:beyond}
the twin gains more, mostly on multi-key 2 and 3, and leads at every length, by 5.9 at 256k; on HELMET it leads by
1.0, 2.4 and 1.8 points at 32k, 64k and 128k, and on LongBench by 1.2. Trained at 8k only, NoPE leads far past its
window (58.4 and 54.9 against 49.0 and 25.2 at 128k and 256k), so the twin's lead comes with the 64k stages. Why
this layout extends worse without RoPE than the 8B 25\% one, which leads at 128k and 256k, is open.

\begin{table}[h]
\centering\small
\setlength{\tabcolsep}{2pt}
\adjustbox{max width=\textwidth}{%
\begin{tabular}{lccccccc}
\toprule
 & 8k & 32k & 64k & 128k & 256k & short & GSM8K \\
\midrule
\multicolumn{8}{l}{\emph{8k model}} \\
RoPE twin & \textbf{85.5} & \textbf{73.3} & 62.2 & 49.0 & 25.2 & \textbf{63.5} & \textbf{73.6} \\
NoPE & 84.9 & 72.3 & \textbf{64.4} & \textbf{58.4} & \textbf{54.9} & 63.0 & 71.0 \\
\midrule
\multicolumn{8}{l}{\emph{after the second 64k stage (as Table~\ref{tab:main})}} \\
RoPE twin & \textbf{87.9} & \textbf{78.5} & \textbf{75.8} & \textbf{69.3} & 60.2 & \textbf{63.3} & \textbf{72.6} \\
NoPE & 85.2 & 77.9 & 69.1 & 64.5 & \textbf{60.9} & 63.2 & 67.4 \\
\midrule
\multicolumn{8}{l}{\emph{after the key--value stage (App.~\ref{app:beyond})}} \\
RoPE twin & \textbf{88.8} & \textbf{81.0} & \textbf{78.8} & \textbf{75.7} & \textbf{68.5} & \textbf{63.3} & \textbf{73.5} \\
NoPE & 86.2 & 79.5 & 72.9 & 68.1 & 62.6 & 63.1 & 68.3 \\
\bottomrule
\end{tabular}}
\caption{Llama-3.1-8B, 16 MLA + 16 GDN (RULER, 200 samples per task, 100 at 256k; past the trained length NoPE uses the floor
and temperature, the RoPE twin YaRN). Bold: better of the two arms.}
\label{tab:8b50}
\end{table}

\paragraph{Confidence intervals.} For each NoPE$-$RoPE gap in Table~\ref{tab:main} we form a 95\% interval from
the per-task standard errors (the Bernoulli bound where lm-eval reports none), treating the two runs as
independent; since both see the same samples, this overstates the width. Half-widths are 1.7 to 2.9 points. All
seven gaps at 256k and five of seven at 128k are significant NoPE wins; the other two (1B 25\%, 3B 50\%) are ties.
Of the 21 in-window cells of the 64k models, NoPE significantly wins 6, loses 5 (1B 25\% at 8k and 64k, 1B 50\% and
8B at 64k, 8B at 8k) and ties 10. For HELMET (Table~\ref{tab:beyond}) we resample questions within each dataset,
paired across arms. NoPE's leads on Qwen at 64k and 128k (both ratios) and on 8B at 128k are significant, as is
the RoPE twin's on Llama-3.2-3B 50\% at 32k and 64k ($-2.7$ [$-4.9$, $-0.6$] and $-4.4$ [$-7.2$, $-1.7$]); the other
eight intervals, including all three on Llama-3.2-3B 25\%, contain zero.

\paragraph{YaRN factor.} Each RoPE twin extends with the YaRN factor it was trained with ($L/2048$ for Llama,
$L/32\text{k}$ for Qwen). Halving or doubling it (100 samples per task) scores lower in all eight
model--length cells of the 3B and Qwen twins at 128k and 256k: at 25\% on Llama, 13.4 and 44.6 against 45.4 at
128k, and 12.5 and 37.3 against 39.4 at 256k; at 50\%, 1.8 and 50.5 against 53.7, and 1.3 and 35.3 against
43.5; on Qwen the three factors are within 0.3 to 8.2 points (25\%: 25.8, 25.9, 26.1 at 128k; 50\%: 27.1, 34.9,
35.3). The best factor stays below the NoPE hybrid in every cell, by 0.7 to 27.8 points.

\paragraph{Temperature for the RoPE twins.} We also apply our attention temperature (Eq.~\ref{eq:temp}, $T$ =
64k) to every RoPE twin on top of its YaRN scaling. It helps the Qwen and 1B twins (Qwen 50\% at 256k: 17.7 to
35.0) and lowers the Llama-3B and 8B twins at 256k (Llama 25\%: 39.4 to 31.5). Against each twin's better setting,
NoPE still leads at 256k on every model of Table~\ref{tab:main}, by 4.5 to 20.8 points (Llama-3B 13.4 and 8.1, Qwen 18.4 and 10.5, 8B 4.5,
1B 10.0 and 20.8). At 128k it leads on five of seven; the other two, Llama-3B 50\% (twin 54.5, NoPE 54.4) and 1B 25\%
(38.9 and 36.5), are the two cells already tied with YaRN alone.

\paragraph{Native RoPE.} Our Llama RoPE twins follow HyLo: the MLA initialization trains at 2k without scaling and
later stages use YaRN. M1 \citep{wang2025m1} instead keeps the base model's RoPE. We retrain the full-budget
Llama-3.2-3B 25\% twin this way, with Llama-3's RoPE (base $5\cdot10^5$, its own scaling to 128k) in every stage
and no YaRN at evaluation. It is level on short tasks (59.6 against 59.4; GSM8K 61.3 against 60.5) but extends
worse. Trained at 8k it scores 72.3, 38.0, 31.7 and 18.4 at 8k, 32k, 64k and 128k (HyLo-style twin with YaRN:
73.3, 56.6, 48.4 and 33.6); after the 64k stage, 56.1, 45.9, 39.2 and 14.9 at 32k to 256k (HyLo-style: 60.1,
53.5, 45.4 and 39.4; NoPE: 60.0, 52.0, 52.5 and 52.8). On HELMET (S3 models, 32k--128k) it averages 40.1,
33.0 and 27.4, against 45.2, 35.2 and 30.1 for the HyLo-style twin and 38.9, 32.4 and 30.7 for NoPE. The HyLo-style
twin is thus the stronger RoPE baseline, and the one we compare against.

\paragraph{Early schedules with the fix.} Random removal is best without the fix (Table~\ref{tab:removal}). With
the floor and temperature, hard removal scores 61.6, 56.4, 51.7, 49.0 and 44.1 at 16k to 256k, within $-0.1$ to
$+2.9$ points of random removal, while late removal trails both by 2.8 to 8.1. Once the linear layers are fixed,
what matters is removing RoPE early, not the exact early schedule.

\paragraph{Dense DroPE.} We drop RoPE from Llama-3.2-3B-Instruct and recalibrate it at 8k in two ways. On our
25\% budget (same data, teacher, learning rate and 2.5B tokens as our 25\% hybrids) it keeps short-context ability
(short tasks 55.6, GSM8K 48.8, against 60.9 and 62.5 for the base) and answers at 4k (needle 100\%, SQuAD 49\% on
20 samples), but at its own 8k length it scores 11.0 on RULER and produces repetitive text on every essay-haystack
and QA task; temperature does not help (at most 6.9 past 8k). With DroPE's released Llama-2 recipe
\citep{gelberg2025drope} (language-modeling loss on FineWeb-Edu, AdamW at $10^{-4}$, 2M tokens per step, no QK-norm)
it recovers in-window retrieval: 59.2 at 8k after 10.5B tokens (their released configuration) and 64.9 after 20B
(the budget they report), with short tasks 55.8 and 57.0. Past 8k it still fails: 8.3 and 11.1 at 16k, at most
3.3 from 32k on, and with our temperature 9.5 and 13.2 at 16k and at most 9.5 beyond. Our hybrid, on an eighth of
those tokens, keeps 67.5 at 8k and 61.5 and 56.4 at 16k and 32k with the fixes; we attribute the difference to its
GDN layers, which supply the order and locality that a dense NoPE model must learn from attention alone. DroPE
itself tunes a logit scale per target length on held-out perplexity rather than using a fixed temperature, and
reports LongBench question answering and summarization rather than RULER for its 7B model. Its released
Llama-2-7B checkpoint, in our harness (200 samples, $T$ = 4k), scores 51.9 at 4k against 80.8 for Llama-2-7B,
and 4.0 at 8k (4.3 with our temperature) against 56.5 for Llama-2-7B with YaRN.

\paragraph{Other layouts.} Does the collapse need GDN layers below the first attention layer? We train NoPE hybrids
at the 25\% budget on three more layouts (Table~\ref{tab:layouts}): attention first ($\{0,2,5,8,14,21,24\}$, the
search with layer 0 forced to stay MLA), the same without layer 0, and Kimi Linear's uniform 3:1 interleave (MLA at
3, 7, \dots, 27). All collapse natively past $T$, like CARVE, so the excess memory is in the GDN layers wherever
they sit. The floor fixes every layout once it covers those layers: in the attention-first model no GDN layer
precedes attention, so the early-scope floor is empty (temperature alone: 19.8 and 16.5 at 32k and 64k), while the
floor on all GDN layers reaches 55.1 and 51.0, within noise of CARVE. Without layer 0 the early-scope floor
works again, and flooring all GDN layers gives the same (54.0 and 50.0). Layout thus only decides which GDN layers
the floor must cover. Uniform 3:1 is 15.6 points below CARVE at 8k and stays 12 to 17 points behind with the fixes.

\begin{table}[h]
\centering\small
\setlength{\tabcolsep}{2.5pt}
\adjustbox{max width=\textwidth}{%
\begin{tabular}{lccccccc}
\toprule
 & \multicolumn{3}{c}{native} & \multicolumn{4}{c}{floor + temperature} \\
\cmidrule(lr){2-4}\cmidrule(lr){5-8}
MLA layers & 8k & 16k & 32k & 16k & 32k & 64k & 128k \\
\midrule
CARVE $\{2,5,8,14,15,21,24\}$ & \textbf{67.5} & \textbf{49.1} & \textbf{16.7} & \textbf{61.5} & \textbf{56.4} & \textbf{51.8} & \textbf{46.1} \\
$\{0,2,5,8,14,21,24\}$ (all GDN) & 63.6 & 43.9 & 15.5 & 59.1 & 55.1 & 51.0 & 44.3 \\
$\{2,5,8,14,21,24\}$ & 64.0 & 43.7 & 14.6 & 58.7 & 53.8 & 50.3 & 44.2 \\
uniform 3:1 $\{3,7,\dots,27\}$ & 51.9 & 26.0 & 11.7 & 45.9 & 39.7 & 37.7 & 34.0 \\
\bottomrule
\end{tabular}}
\caption{NoPE hybrids on other attention layouts (Llama-3.2-3B, 25\% budget at 8k; RULER, 100 samples per task).
The floor acts on the GDN layers before the first MLA layer, or on all GDN layers where marked.}
\label{tab:layouts}
\end{table}

\paragraph{Decoupled key.} After RoPE removal each MLA logit is $q^{C\top}k^C(c) + \mu^2 q^{R\top}k^R$, where $c$ is
the 128-dimensional cached latent and $k^R$ the 64-dimensional decoupled key (unrotated, shared by all heads) cached beside it. Dropping $q^{R\top}k^R$,
or replacing $k^R$ by its least-squares prediction $Mc$ from the latent and absorbing $M^\top q^R$ into the query,
would cut the attention cache by a third. On the 25\% Llama NoPE model, $q^{R\top}k^R$ carries 58 to 72\% of the
logit variance in every MLA layer, and the latent predicts $k^R$ with $R^2$ 0.73 to 0.91. Both edits destroy
retrieval at inference (RULER 2.0, 1.5 and 0.1 at 8k, 16k and 32k for dropping, 2.1, 1.6 and 0.5 for folding;
unmodified 67.5, 49.2 and 16.7) and cost 11 points on MMLU (38.7 and 38.6 against 49.8) and 8 to 11 on WinoGrande.
The 64 dimensions are thus not a leftover of RoPE; plausibly, as the only key channel computed directly from the
hidden state, they carry most of what attention matches on. Removing them would need training.

\paragraph{CARVE beyond RULER.} CARVE targets retrieval, so we also compare the layout pairs on HELMET (category
mean) and LongBench (64k NoPE models, 25\%). On Qwen3, CARVE against even spacing gives 26.6, 22.7 and 21.9
against 23.1, 22.1 and 21.4 on HELMET at 32k, 64k and 128k, and 23.9 against 20.9 on LongBench (+0.9 without TREC,
where it scores 57.0 against 21.5). At 8B, CARVE against SMART gives 38.1, 31.2 and 30.6 against 38.6, 31.8 and
29.7, and 33.0 against 32.4. CARVE never trails by more than 0.6 points, but its large gains are on retrieval,
which $J$ scores.

\section{Natively pretrained hybrids: Qwen3.5}
\label{app:qwen35}

\paragraph{Setup.} Qwen3.5-2B and 4B \citep{qwen2026qwen35} have 24 and 32 layers, gated softmax attention in every
fourth layer from layer 3 and GDN in the others, a native context of 262k, and RoPE on 64 of the 256 query--key
dimensions of each attention head. We keep the architecture and distill the text model from Qwen3.5-9B with our
loss and SFT mix: 2.62B tokens at 8k (25\% of the mix; learning rate $6\cdot10^{-5}$, cosine, 1\% warmup), then
1.05B at 64k (10\%; $3\cdot10^{-5}$). The NoPE arm removes RoPE from the rotary dimensions on random steps in the
first 30\% of the 8k stage; the RoPE twin keeps it. Past $T$ = 64k the NoPE model uses the temperature and the
floor ($r_{\min} = 4$) on GDN layers 0--2, before the first attention layer; the twin uses its native RoPE, YaRN
(factor $L/64\text{k}$) or our temperature. RULER uses 200 samples per task (100 for most runs at 256k); short tasks
are the nine of \S\ref{sec:setup}, without GSM8K. The original models score 71.7, 72.1 and 76.4 (2B) and 85.7,
87.7 and 87.5 (4B) at 8k, 16k and 32k.

\begin{table}[h]
\centering\small
\setlength{\tabcolsep}{3pt}
\adjustbox{max width=\textwidth}{%
\begin{tabular}{lcccccc}
\toprule
 & \multicolumn{3}{c}{Qwen3.5-2B} & \multicolumn{3}{c}{Qwen3.5-4B} \\
\cmidrule(lr){2-4}\cmidrule(lr){5-7}
 & 64k & 128k & 256k & 64k & 128k & 256k \\
\midrule
original & 73.8 & 75.0 & 77.6 & 87.1 & 83.9 & 81.2 \\
\midrule
RoPE twin, native & 56.8 & 49.6 & 40.0 & \textbf{73.1} & 68.7 & 56.9 \\
\quad + YaRN & 56.8 & 51.5 & 42.7 & \textbf{73.1} & 66.0 & 57.0 \\
\quad + temperature & 56.8 & 53.1 & 43.6 & \textbf{73.1} & \textbf{69.4} & 56.6 \\
NoPE, native & \textbf{63.4} & 47.0 & 27.0 & 72.5 & 64.5 & 52.8 \\
\quad + temperature & \textbf{63.4} & 51.0 & 42.3 & 72.5 & 65.9 & \textbf{58.6} \\
\quad + floor & \textbf{63.4} & 53.6 & 40.8 & 72.5 & 63.4 & 50.0 \\
\quad + floor + temperature & \textbf{63.4} & \textbf{58.5} & \textbf{51.4} & 72.5 & 65.5 & 55.9 \\
\midrule
short: original / twin / NoPE & \multicolumn{3}{c}{56.5 / 58.7 / 58.5} & \multicolumn{3}{c}{64.5 / 63.1 / 63.7} \\
\bottomrule
\end{tabular}}
\caption{RULER (13-task mean) of the 64k-trained Qwen3.5 students and the original models (native; trained to
262k). YaRN, floor and temperature are the identity at 64k, so those cells repeat native. Bold: best
student.}
\label{tab:qwen35}
\end{table}

\paragraph{Results} (Table~\ref{tab:qwen35}). At 2B, NoPE (with the fixes past $T$) leads every twin setting at
every length, and each fix helps on its own at 128k (temperature $+4.0$, floor $+6.6$, both $+11.5$). At 4B the
two are level at 64k (72.5 against 73.1), the twin leads at 128k (69.4 against at best 65.9), and they are level
at 256k (55.9 against 57.0; 58.6 with the temperature alone). The floor lowers the 4B NoPE model at 128k and
256k, which it does on no other model we test, and we do not know why. Short-task scores are within 0.6 points
between the arms; both students exceed the original at 2B and trail it by 0.8 to 1.4 points at 4B.

\paragraph{GDN memory.} We replay the gated delta rule as in App.~\ref{app:diag} at 128k and take, per model, the
largest share of one head's weight more than 64k tokens back (Table~\ref{tab:q35mem}). The original models
already have such heads, in the early layers and throughout the network, so long-memory GDN heads are not an
artifact of building the hybrid from a transformer (64k is, however, inside the originals' trained length). The
floor removes them in layers 0--2, where it acts, and leaves the later layers unchanged.

\begin{table}[h]
\centering\small
\setlength{\tabcolsep}{4pt}
\begin{tabular}{lcccc}
\toprule
 & \multicolumn{2}{c}{Qwen3.5-2B} & \multicolumn{2}{c}{Qwen3.5-4B} \\
\cmidrule(lr){2-3}\cmidrule(lr){4-5}
 & layers 0--2 & all & layers 0--2 & all \\
\midrule
original & 20.2 & 29.0 & 19.0 & 34.0 \\
RoPE twin & 17.2 & 20.1 & 9.5 & 28.5 \\
NoPE & 18.8 & 19.0 & 14.2 & 29.2 \\
NoPE + floor & 0.4 & 21.4 & 0.8 & 29.6 \\
\bottomrule
\end{tabular}
\caption{Largest share (\%) of one GDN head's weight more than 64k tokens back at 128k (essay haystack).}
\label{tab:q35mem}
\end{table}

\section{Other linear blocks}
\label{app:blocks}

\paragraph{Setup.} We swap the linear block of the Llama-3.2-3B 25\% hybrid of Table~\ref{tab:removal} (MLA at
CARVE's $\{2,5,8,14,15,21,24\}$, 21 linear layers) and keep everything else: Mamba-2 \citep{dao2024mamba2}
(per-head data-dependent decay, no delta rule), KDA \citep{kimi2025linear} (per-channel data-dependent decay with
the delta rule) and Lightning attention \citep{minimax2025} (fixed per-head decays). KDA and Lightning use GDN's
heads (9 of dimension 256), short convolution and gated output norm, and KDA uses GDN's decay initialization. Each block
gets its own Stage-0 all-linear model by the layer-wise distillation of App.~\ref{app:train} (2k), then the 8k
distillation of Table~\ref{tab:removal} (2.5B tokens), as a NoPE arm (random removal schedule) and a RoPE twin.
The GDN pair is that of Table~\ref{tab:removal}, re-evaluated in the same pipeline (within 0.2 points). Past $T$
the NoPE arms use the floor ($r_{\min} = 4$, linear layers 0--1) and the temperature, the twins YaRN (factor
$L/2048$); RULER uses 100 samples per task. We also measure the largest share of one head's weight beyond $T$ at
32k in layers 0--1 (App.~\ref{app:diag}) and the held-out $R^2$ of a $\log$-position probe after linear layer~0.

\begin{table}[h]
\centering\small
\setlength{\tabcolsep}{3pt}
\adjustbox{max width=\textwidth}{%
\begin{tabular}{llcccccccc}
\toprule
 & & \multicolumn{3}{c}{native} & \multicolumn{2}{c}{fixes} & & & \\
\cmidrule(lr){3-5}\cmidrule(lr){6-7}
block & arm & 8k & 16k & 32k & 16k & 32k & short & past $T$ & $R^2$ \\
\midrule
GDN & RoPE & 68.1 & 40.0 & 13.6 & \textbf{61.9} & 51.4 & \textbf{58.6} & 48.0 & 0.83 \\
 & NoPE & 67.5 & 49.4 & 16.7 & 61.4 & \textbf{56.4} & 58.1 & 47.5 (1.6) & 0.89 \\
\midrule
Mamba-2 & RoPE & 63.6 & 35.5 & 8.1 & \textbf{54.8} & 44.1 & \textbf{57.1} & 57.9 & 0.14 \\
 & NoPE & 64.0 & 11.5 & 0.2 & 54.3 & \textbf{45.3} & 56.5 & 61.5 (2.8) & 0.51 \\
\midrule
KDA & RoPE & 67.6 & 41.2 & 12.0 & \textbf{59.6} & 45.2 & \textbf{59.1} & 58.5 & 0.87 \\
 & NoPE & 66.6 & 39.7 & 4.0 & 57.5 & \textbf{53.5} & 58.6 & 56.2 (2.4) & 0.91 \\
\midrule
Lightning & RoPE & 62.0 & 36.3 & 12.0 & \textbf{55.2} & \textbf{45.8} & \textbf{57.7} & 0.0 & 0.20 \\
 & NoPE & 63.1 & 36.9 & 8.7 & 51.9 & 42.0 & 56.7 & 0.0 (0.0) & 0.30 \\
\bottomrule
\end{tabular}}
\caption{Linear blocks in the 8k-trained Llama-3.2-3B 25\% hybrid. Past $T$: YaRN for RoPE, floor +
temperature for NoPE (KDA: floor per channel), and the largest share (\%) of one head's weight beyond $T$ at 32k in
linear layers 0--1. $R^2$: $\log$-position probe after linear layer~0. Bold: better arm.}
\label{tab:blocks}
\end{table}

\paragraph{Results} (Table~\ref{tab:blocks}). With every block the NoPE model is within 1.1 points of its twin at 8k
and on short tasks, so each block's linear layers take over position inside the window. Past it the outcome depends on
the block. With GDN NoPE leads at 32k (56.4 against 51.4); with Mamba-2 the arms are level (45.3 against 44.1 at
32k, 54.3 against 54.8 at 16k); with Lightning the twin leads by 3.3 and 3.8 points. With KDA, once the floor acts
per channel (below), NoPE trails by 2.1 at 16k and leads by 8.3 at 32k (53.5 against 45.2). The 32k lead follows how
much position the first linear layer writes, in the same order: the probe reads it best after KDA and GDN layer~0
($R^2$ 0.91 and 0.89), less after Mamba-2 (0.51) and least after Lightning (0.30), whose fixed decays put no weight
beyond $T$, so the floor has nothing to cut and only the temperature helps (36.9 to 51.9 at 16k).

\paragraph{KDA needs the floor per channel.} A per-head floor leaves the KDA model unchanged: every head's mean
memory $r = T\cdot\overline{|g|}$ is 1.4k to 17k tokens, far above $r_{\min}$, yet single heads put up to 56\% of
their weight beyond $T$, because a few slow channels carry it inside heads whose mean decay is fast. We therefore
apply the floor per channel: a channel $c$ with $r_c < r_{\min}$ gets $b_c \mathrel{+}= \log(r_{\min}/r_c)$ on its
decay bias, which scales its decay by about $r_{\min}/r_c$ since $\mathrm{softplus}(z) \approx e^{z}$ for slow
channels (four refinement steps absorb the curvature). This cuts the largest share beyond $T$ from 56.2\% to
2.4\% and raises RULER from 39.7 and 4.0 to 56.3 and 48.6 at 16k and 32k (57.5 and 53.5 with the temperature). The decay stretch of App.~\ref{app:pretrain} with the
temperature instead gives 56.9 and 18.9 at 16k and 32k. The upcycled KDA hybrid thus remembers too long, like the upcycled GDN ones and unlike
our pretrained KDA hybrids, as App.~\ref{app:kimi} predicts if the error's direction comes from how the decays were
obtained.

\section{LongBench and HELMET}
\label{app:beyond}

\paragraph{Setup.} We also test the 64k hybrids on LongBench \citep{bai2024longbench} (16
English tasks, inputs mostly under 32k) and HELMET \citep{yen2025helmet} (recall, RAG, reranking, in-context
learning and long-document QA at set lengths up to 128k). Past 64k, NoPE uses the floor and temperature and the RoPE models YaRN; dense
models run only inside their windows. For Llama, both arms first get one more 64k stage (stage 4, S4; about 1B tokens) on 9\% of the SFT mix plus
3,871 synthetic key--value retrieval chats (about 100M of the tokens; JSON, line and CSV stores of 4k to 48k tokens,
written in our own wording). It raises RULER for both arms, moves short tasks by at most 0.3 points and lowers
GSM8K by 0.4 to 2.1 points. HELMET's recall task shares its format, so Table~\ref{tab:main} keeps the S3 models (8B:
S3b). HyLo and Zebra-Llama have no such stage, so on Llama our
margins over them in this appendix include it.

\begin{table*}[t]
\centering\small\setlength{\tabcolsep}{2.5pt}
\begin{tabular}{lccccccc|ccc}
\toprule
Model & 1-doc & multi & summ. & few-shot & synth. & code & avg & 0--4k & 4--8k & 8k+ \\
\midrule
Llama-3.2-3B & 39.2 & 22.4 & 27.6 & 69.1 & 45.5 & 46.0 & 41.1 & 40.4 & 39.1 & 37.7 \\
Zebra-Llama 6/22 & 15.5 & 9.1 & 17.0 & 27.1 & 3.1 & 30.9 & 17.1 & 35.1 & 16.4 & 3.0 \\
HyLo 6/22 & \textbf{29.3} & 27.1 & 25.9 & 61.3 & \textbf{6.0} & 43.0 & 33.0 & 37.7 & 30.7 & \textbf{32.8} \\
NoLo-RoPE 25\% & 27.7 & 26.0 & \textbf{26.7} & \textbf{63.8} & 3.5 & \textbf{45.9} & 33.2 & \textbf{39.4} & \textbf{31.5} & 30.3 \\
NoLo-NoPE 25\% & 27.2 & \textbf{30.5} & 26.4 & 63.6 & 2.5 & 42.2 & \textbf{33.3} & 38.5 & 31.3 & 32.1 \\
NoLo-RoPE 50\% & 29.6 & \textbf{26.2} & \textbf{26.9} & \textbf{64.8} & 3.8 & \textbf{42.9} & \textbf{33.5} & 38.6 & 32.1 & 29.8 \\
NoLo-NoPE 50\% & \textbf{34.0} & 26.0 & 26.3 & 60.9 & \textbf{4.4} & 40.9 & 33.3 & \textbf{39.4} & \textbf{32.9} & \textbf{29.9} \\
\midrule
Llama-3.1-8B & 34.2 & 24.7 & 28.6 & 70.0 & 51.2 & 54.9 & 42.8 & 43.2 & 41.7 & 40.4 \\
Zebra-Llama 8/24 & 24.7 & 19.2 & 24.4 & 54.6 & 2.8 & 34.1 & 27.6 & 36.1 & 28.1 & 22.6 \\
NoLo-RoPE 8B & \textbf{31.3} & \textbf{32.3} & \textbf{27.2} & 66.6 & \textbf{7.9} & 48.4 & \textbf{36.6} & \textbf{41.7} & \textbf{35.0} & \textbf{35.9} \\
NoLo-NoPE 8B & 27.8 & 28.6 & 27.0 & \textbf{68.1} & 5.0 & \textbf{49.7} & 35.2 & 38.6 & 33.5 & 35.0 \\
\midrule
Qwen3-1.7B & 10.7 & 8.7 & 22.0 & 63.3 & 44.5 & 42.8 & 30.6 & 29.1 & 30.1 & 26.8 \\
HyLo 7/21 & 9.5 & \textbf{8.5} & 23.3 & 52.4 & \textbf{3.9} & \textbf{43.4} & 23.5 & 26.8 & 22.3 & 22.6 \\
NoLo-RoPE 25\% & 10.4 & 8.4 & \textbf{24.9} & \textbf{61.8} & \textbf{3.9} & 39.4 & \textbf{25.2} & 28.2 & \textbf{24.9} & 22.6 \\
NoLo-NoPE 25\% & \textbf{11.3} & 8.3 & 24.8 & 57.3 & 3.2 & 42.2 & 24.7 & \textbf{28.5} & 24.5 & \textbf{22.9} \\
HyLo 14/14 & \textbf{16.3} & 8.1 & \textbf{25.1} & 61.7 & 4.7 & 35.5 & 25.9 & \textbf{29.0} & 25.4 & 23.5 \\
NoLo-RoPE 50\% & 11.2 & 8.4 & \textbf{25.1} & \textbf{62.3} & \textbf{6.9} & \textbf{41.6} & \textbf{26.1} & \textbf{29.0} & \textbf{26.5} & 22.6 \\
NoLo-NoPE 50\% & 10.7 & \textbf{8.6} & 24.9 & 59.8 & 5.0 & 34.5 & 24.4 & 27.3 & 23.9 & \textbf{23.7} \\
\bottomrule
\end{tabular}
\caption{LongBench (16 English tasks, 64k window) by category and, right, by input length (LongBench-E
buckets). Bold: best hybrid per base and ratio. Most inputs are under 32k, where the floor and temperature are
inactive.}
\label{tab:longbench}
\end{table*}

\paragraph{LongBench} (Table~\ref{tab:longbench}) mostly fits in 32k, so it measures in-window quality. All upcycled hybrids are close there: the twins differ by 0.1 to 1.7 points (NoPE
ahead only on Llama-3.2-3B at 25\%), HyLo is within 1.5 points of NoPE (ahead on Qwen at 50\%), and all are well
ahead of Zebra-Llama. Every hybrid loses the synthetic passage counting and retrieval tasks that the dense bases
solve. Split by input length, NoPE's standing improves with length: on inputs over 8k words it matches or
beats its RoPE twin in four of five pairs (by 0.1 to 1.8 points; 0.9 behind at 8B), while under 4k words it
trails in three of five. Averaged over the five pairs, NoPE minus RoPE is $-0.9$, $-0.8$ and $+0.5$ points for
0--4k, 4--8k and 8k+ words.

\begin{table}[h]
\centering\small\setlength{\tabcolsep}{2.5pt}
\begin{tabular}{llccccc}
\toprule
Model & $L$ & recall & RAG & rerank & ICL & avg \\
\midrule
Llama-3.1-8B & 32k & 100.0 & 65.0 & 43.3 & 77.5 & 71.5 \\
 & 64k & 100.0 & 63.6 & 32.7 & 78.2 & 68.6 \\
 & 128k & 96.0 & 59.8 & 14.3 & 80.2 & 62.6 \\
\midrule
Zebra-Llama 8/24 & 32k & 0.0 & 25.1 & 0.0 & 28.5 & 13.4 \\
 & 64k & 0.0 & 12.2 & 0.0 & 22.0 & 8.6 \\
 & 128k & 0.0 & 9.7 & 0.0 & 15.8 & 6.4 \\
\midrule
NoLo-RoPE 8B & 32k & \textbf{100.0} & \textbf{57.4} & 10.1 & \textbf{76.2} & \textbf{60.9} \\
 & 64k & 92.0 & \textbf{53.9} & \textbf{0.9} & 75.2 & 55.5 \\
 & 128k & 81.0 & 50.0 & 0.2 & \textbf{75.8} & 51.7 \\
\midrule
NoLo-NoPE 8B & 32k & 99.0 & 56.8 & \textbf{11.1} & 73.2 & 60.0 \\
 & 64k & \textbf{93.0} & 53.6 & 0.7 & \textbf{75.5} & \textbf{55.7} \\
 & 128k & \textbf{92.0} & \textbf{51.2} & \textbf{0.6} & 75.5 & \textbf{54.8} \\
\bottomrule
\end{tabular}
\caption{HELMET for the 8B 25\% hybrids (bold: better hybrid). Recall: JSON key--value (100 samples); RAG: NQ,
TriviaQA, HotpotQA, PopQA (50 each, substring EM); rerank: MS MARCO (NDCG@10); ICL: TREC coarse/fine,
Banking77, Clinic150 (100 each).}
\label{tab:helmet}
\end{table}

\begin{table}[h]
\centering\small\setlength{\tabcolsep}{2.5pt}
\begin{tabular}{lcccccc}
\toprule
 & \multicolumn{3}{c}{25\% attention} & \multicolumn{3}{c}{50\% attention} \\
\cmidrule(lr){2-4}\cmidrule(lr){5-7}
Model & 32k & 64k & 128k & 32k & 64k & 128k \\
\midrule
\multicolumn{7}{l}{\emph{Llama-3.2-3B} (dense: 60.6, 50.5, 43.5)} \\
Zebra-Llama & 0.8 & 1.4 & 1.1 & 5.0 & 3.5 & 2.0 \\
HyLo & 43.5 & 34.8 & 27.7 & 45.4 & 38.0 & 32.1 \\
NoLo-RoPE & \textbf{55.0} & \textbf{48.5} & \textbf{43.6} & \textbf{58.2} & \textbf{52.3} & 43.5 \\
NoLo-NoPE & 53.9 & 47.4 & 41.8 & 55.5 & 47.9 & \textbf{43.9} \\
\midrule
\multicolumn{7}{l}{\emph{Llama-3.1-8B} (dense: 71.5, 68.6, 62.6)} \\
Zebra-Llama & 13.4 & 8.6 & 6.4 & 6.7 & 2.5 & 2.0 \\
NoLo-RoPE & \textbf{60.9} & 55.5 & 51.7 & \textbf{62.5} & \textbf{58.0} & \textbf{55.3} \\
NoLo-NoPE & 60.0 & \textbf{55.7} & \textbf{54.8} & 61.5 & 55.6 & 53.5 \\
\midrule
\multicolumn{7}{l}{\emph{Qwen3-1.7B} (dense: 50.2, 41.3, 24.4)} \\
HyLo & 26.7 & 25.1 & 24.8 & 31.2 & 26.8 & 25.5 \\
NoLo-RoPE & \textbf{38.5} & 28.5 & 26.5 & 36.0 & 29.5 & 26.2 \\
NoLo-NoPE & 37.6 & \textbf{34.5} & \textbf{32.1} & \textbf{37.2} & \textbf{31.9} & \textbf{28.1} \\
\bottomrule
\end{tabular}
\caption{Beyond RULER: HELMET average (recall, RAG, reranking, in-context learning) at its 32k--128k lengths
(bold: best hybrid). Llama hybrids: S4, with the synthetic key--value stage; Qwen: S3; HyLo and Zebra-Llama: public
checkpoints (6/22 and 14/14; Qwen 7/21 and 14/14; 8B 8/24 and 16/16).}
\label{tab:beyond}
\end{table}

\paragraph{HELMET} (Tables~\ref{tab:helmet} and~\ref{tab:beyond}). Both NoLo arms beat HyLo at every length on
Llama-3.2-3B, by 9.9 to 15.9 points, and NoPE beats it on Qwen, by 2.6 to 10.9; Zebra-Llama stays under 14.
On Llama the key--value stage is part of this margin. Before it, at 32k, 64k and 128k, the 25\% models score
38.9, 32.4 and 30.7 (NoPE) and 45.2, 35.2 and 30.1 (RoPE) against 43.5, 34.8 and 27.7 for HyLo, and the 50\%
models 45.4, 31.6 and 29.1 and 45.9, 34.7 and 32.6 against 45.4, 38.0 and 32.1: only the 25\% RoPE twin then
leads HyLo at every length, and NoPE leads it only at 128k at 25\%. On Qwen, without such a stage, NoPE leads HyLo
everywhere. On
Qwen NoPE leads its twin everywhere but 32k at 25\% (0.9 behind), and at 128k both NoPE hybrids beat the dense
base (32.1 and 28.1 against 24.4). On Llama-3.2-3B RoPE leads by 1.1 to 1.8 points at 25\%, and at 50\% by 2.7
and 4.4 at 32k and 64k, with NoPE 0.4 ahead at 128k. At 8B 25\% the twins are within a point at 32k and 64k and NoPE
leads at 128k (paired bootstrap gaps $-0.9$ [$-2.4$, 0.7], $+0.2$ [$-2.0$, 2.4] and $+3.1$ [0.9, 5.4]); at 8B 50\%
the RoPE twin leads by 1.0, 2.4 and 1.8 (App.~\ref{app:more}). Exact
recall, copying a 36-character value after matching one of hundreds of near-identical keys, is where position
helps most and what the key--value stage improves: before it, the 8B NoPE hybrid recalled 68, 57 and 37 of 100
(RoPE 86, 63 and 50) and trailed by 0.8 to 4.2 points on average. Reranking orders 285, 600 and 1,000 MS MARCO
passages at 32k, 64k and 128k by writing out their IDs, so it gets harder with length for every model (dense 8B:
43.3 to 14.3). Every hybrid, RoPE or NoPE, nearly fails it: most outputs copy the demonstration's ranking or list
repeated or consecutive IDs, an exact-copying failure as in recall, not a positional one.

\begin{table*}[t]
\centering\small\setlength{\tabcolsep}{3pt}
\begin{tabular}{lccc|ccc|ccc|ccc}
\toprule
 & \multicolumn{3}{c|}{NarrativeQA} & \multicolumn{3}{c|}{$\infty$Bench En.QA} & \multicolumn{3}{c|}{$\infty$Bench En.MC} & \multicolumn{3}{c}{Average} \\
Model & 32k & 64k & 128k & 32k & 64k & 128k & 32k & 64k & 128k & 32k & 64k & 128k \\
\midrule
\multicolumn{13}{l}{\emph{Llama-3.2-3B}} \\
Llama-3.2-3B & 19.4 & 19.6 & 16.5 & 18.3 & 19.2 & 19.5 & 35.0 & 43.0 & 41.0 & 24.2 & 27.3 & 25.6 \\
Zebra-Llama 6/22 & 2.3 & 2.4 & 2.9 & 1.8 & 1.2 & 2.3 & 11.0 & 10.0 & 10.0 & 5.1 & 4.5 & 5.1 \\
HyLo 6/22 & 18.3 & 16.4 & 18.7 & 17.4 & 17.9 & 14.0 & 28.0 & \textbf{38.0} & \textbf{38.0} & 21.2 & 24.1 & 23.5 \\
NoLo-RoPE 25\% & 22.8 & 18.6 & 22.2 & \textbf{18.0} & \textbf{19.5} & 15.1 & \textbf{39.0} & 35.0 & 37.0 & \textbf{26.6} & \textbf{24.3} & \textbf{24.8} \\
NoLo-NoPE 25\% & \textbf{24.4} & \textbf{18.9} & \textbf{24.7} & 16.4 & 14.9 & \textbf{17.2} & 28.0 & 21.0 & 31.0 & 23.0 & 18.3 & 24.3 \\
Zebra-Llama 14/14 & 2.5 & 3.0 & 3.2 & 2.3 & 3.5 & 3.4 & 20.0 & 17.0 & 4.0 & 8.3 & 7.8 & 3.6 \\
HyLo 14/14 & 19.6 & 21.6 & 23.0 & 15.3 & 18.7 & 19.7 & 28.0 & 34.0 & 30.0 & 21.0 & 24.8 & 24.2 \\
NoLo-RoPE 50\% & \textbf{23.1} & 19.1 & 20.1 & 20.9 & 20.5 & 18.1 & 31.0 & 32.0 & 32.0 & 25.0 & 23.9 & 23.4 \\
NoLo-NoPE 50\% & 20.8 & \textbf{22.2} & \textbf{27.4} & \textbf{22.7} & \textbf{25.6} & \textbf{21.5} & \textbf{39.0} & \textbf{38.0} & \textbf{37.0} & \textbf{27.5} & \textbf{28.6} & \textbf{28.6} \\
\midrule
\multicolumn{13}{l}{\emph{Llama-3.1-8B}} \\
Llama-3.1-8B & 29.9 & 30.2 & 27.8 & 32.4 & 41.3 & 40.0 & 51.0 & 50.0 & 49.0 & 37.8 & 40.5 & 39.0 \\
Zebra-Llama 8/24 & 10.9 & 8.2 & 6.9 & 8.4 & 6.4 & 2.7 & 29.0 & 20.0 & 10.0 & 16.1 & 11.5 & 6.5 \\
NoLo-RoPE 25\% & 27.6 & \textbf{28.1} & 29.3 & \textbf{28.5} & 26.8 & 28.1 & \textbf{35.0} & \textbf{44.0} & \textbf{44.0} & \textbf{30.4} & \textbf{33.0} & \textbf{33.8} \\
NoLo-NoPE 25\% & \textbf{27.9} & 27.3 & \textbf{31.2} & 27.8 & \textbf{30.7} & \textbf{29.5} & 30.0 & 32.0 & 33.0 & 28.6 & 30.0 & 31.2 \\
\midrule
\multicolumn{13}{l}{\emph{Qwen3-1.7B}} \\
Qwen3-1.7B & 28.8 & 26.4 & 22.8 & 25.9 & 23.7 & 15.4 & 43.0 & 52.0 & 36.0 & 32.6 & 34.0 & 24.7 \\
HyLo 7/21 & \textbf{22.3} & 22.1 & 23.3 & 12.9 & 15.2 & 15.1 & \textbf{42.0} & \textbf{47.0} & 40.0 & \textbf{25.8} & 28.1 & 26.1 \\
NoLo-RoPE 25\% & \textbf{22.3} & 22.3 & 25.2 & 15.0 & 15.7 & 12.7 & 38.0 & \textbf{47.0} & \textbf{45.0} & 25.1 & 28.4 & 27.6 \\
NoLo-NoPE 25\% & 17.6 & \textbf{23.7} & \textbf{28.1} & \textbf{15.9} & \textbf{21.9} & \textbf{20.8} & 38.0 & 42.0 & 42.0 & 23.8 & \textbf{29.2} & \textbf{30.3} \\
HyLo 14/14 & \textbf{25.0} & 22.4 & 25.5 & 14.6 & 13.0 & 14.2 & 35.0 & 42.0 & 35.0 & 24.8 & 25.8 & 24.9 \\
NoLo-RoPE 50\% & 22.5 & 22.1 & \textbf{26.7} & 14.7 & 15.3 & 15.4 & \textbf{36.0} & 41.0 & \textbf{38.0} & 24.4 & 26.1 & \textbf{26.7} \\
NoLo-NoPE 50\% & 19.4 & \textbf{22.9} & 24.9 & \textbf{20.8} & \textbf{19.3} & \textbf{16.4} & \textbf{36.0} & \textbf{43.0} & 32.0 & \textbf{25.4} & \textbf{28.4} & 24.4 \\
\bottomrule
\end{tabular}
\caption{HELMET long-document QA, 100 questions per task and length (NarrativeQA and En.QA: ROUGE-L F1; En.MC:
exact match; bold: best hybrid per base and ratio). Llama hybrids: S4, as in
Table~\ref{tab:beyond}; Qwen runs without the chat template.}
\label{tab:longqa}
\end{table*}

\paragraph{Long-document QA} (Table~\ref{tab:longqa}) is HELMET's remaining category without an LLM judge:
NarrativeQA and InfiniteBench En.QA \citep{zhang2024infinitebench}, scored by ROUGE-L F1 (HELMET's NarrativeQA
score uses a GPT-4o judge, which we do not), and En.MC by exact match. Qwen runs without the chat template, as in
its other HELMET categories; under it the Qwen hybrids open with a thinking block that uses up the 10-token
answer. On free-form QA (mean of NarrativeQA and En.QA) NoPE is within 2 points of its RoPE twin at 32k and ahead in four
of five pairs at 128k, by 1.7 to 5.5 points; at 50\% on Llama-3.2-3B it leads on all three tasks at 64k and 128k
(average $+4.7$ and $+5.2$). Multiple choice is the noisiest part: the Llama models, dense ones included, pick
option A for 41 to 78\% of questions (dense: about 50\%; gold: 20\%), and the arm that leans on it more loses,
NoPE at 25\% and at 8B (74 and 78\%) but RoPE at 50\% (75\%); the Qwen models barely do (20 to 38\%). On the
average NoPE leads its twin in seven of 15 cells (mean over pairs: $-0.6$, $-0.2$ and $+0.5$ at 32k, 64k and
128k), beats HyLo at 128k in three of four pairs, and every NoLo
model is at least 12 points ahead of Zebra-Llama.

\section{Pretraining details}
\label{app:pretrain}

\begin{figure}[h]
\centering
\includegraphics[width=0.6\textwidth]{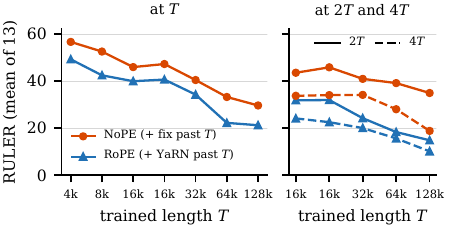}
\caption{Pretrained 3B hybrids at each curriculum stage (Table~\ref{tab:pretrain}): NoPE beats its token-matched
RoPE twin at the trained length $T$ (left) and, with the fix, beats RoPE + YaRN at 2$T$ and 4$T$ (right; stages
s3--s7).}
\label{fig:pretrain}
\end{figure}

\paragraph{Models.} 28 layers, 21 KDA and 7 MLA, hidden size 3072, following the Kimi Linear layout
\citep{kimi2025linear}. KDA is a gated delta-rule linear attention \citep{yang2024deltanet,yang2025gdn} with a
learned per-channel decay. The NoPE model's MLA heads have 64 query--key dimensions and no positional encoding;
the RoPE twin splits them into 32 content and 32 rotary dimensions (decoupled RoPE), so attention has the same size.
The RoPE twin diverged in the first stage, and we resumed it from an earlier checkpoint at half the learning rate
for the rest of that stage, with two stabilizers on the attention logits: a parameter-free RMS norm on the rotary query and key (QK-norm) and MuonClip
\citep{kimi2025k2}. The NoPE model trains stably without them. Both are trained on the same tokens in the same
order.

\paragraph{Curriculum.} All models are trained on FineWeb-Edu \citep{penedo2024fineweb}, the data and budget of
recent linear-attention architecture studies \citep{hatamizadeh2026gdn2}. We pretrain at 4k for 70B tokens and then
extend the context, doubling the sequence length at each stage except one 16k anneal, on fresh tokens
(Table~\ref{tab:curriculum}). In-window RULER falls from 56.6 (s1 at 4k) to 29.6 (s7 at 128k), but every checkpoint
scores 57--60 at 4k: longer RULER is harder, and the later stages are not weaker models.

\begin{table}[h]
\centering\small
\setlength{\tabcolsep}{3pt}
\adjustbox{max width=\textwidth}{%
\begin{tabular}{lccccccc}
\toprule
stage & s1 & s2 & s3 & s4 & s5 & s6 & s7 \\
\midrule
length $T$ & 4k & 8k & 16k & 16k & 32k & 64k & 128k \\
tokens (B) & 70 & 12 & 8 & 10 & 1.5 & 1.5 & 1.5 \\
cumulative (B) & 70 & 82 & 90 & 100 & 101.5 & 103 & 104.5 \\
\bottomrule
\end{tabular}}
\caption{Pretraining curriculum of the 3B KDA hybrid (anneal at 16k). Each stage continues from the
previous checkpoint on fresh FineWeb-Edu tokens.}
\label{tab:curriculum}
\end{table}

\begin{table}[h]
\centering\small
\setlength{\tabcolsep}{3pt}
\adjustbox{max width=\textwidth}{%
\begin{tabular}{lcccccccc}
\toprule
 & & \multicolumn{2}{c}{at $T$ (native)} & \multicolumn{2}{c}{2$\times T$} & \multicolumn{2}{c}{4$\times T$} \\
\cmidrule(lr){3-4}\cmidrule(lr){5-6}\cmidrule(lr){7-8}
stage & $T$ & NoPE & RoPE & NoPE+fix & RoPE+YaRN & NoPE+fix & RoPE+YaRN \\
\midrule
s1 & 4k & \textbf{56.6} & 49.2 & \textbf{50.3} & 38.8 & \textbf{38.8} & 33.4 \\
s2 & 8k & \textbf{52.5} & 42.4 & \textbf{53.0} & 38.2 & \textbf{42.5} & 33.7 \\
s3 & 16k & \textbf{45.9} & 39.9 & \textbf{43.5} & 31.8 & \textbf{33.7} & 24.1 \\
s4 & 16k & \textbf{47.2} & 40.6 & \textbf{45.8} & 31.9 & \textbf{34.0} & 22.5 \\
s5 & 32k & \textbf{40.4} & 34.2 & \textbf{40.9} & 24.2 & \textbf{34.1} & 20.0 \\
s6 & 64k & \textbf{33.2} & 22.2 & \textbf{39.1} & 18.3 & \textbf{28.0} & 15.6 \\
s7 & 128k & \textbf{29.6} & 21.2 & \textbf{34.9} & 14.8 & \textbf{18.8} & 10.1 \\
\bottomrule
\end{tabular}}
\caption{Token-matched 3B KDA hybrids pretrained from scratch (RULER, 50 samples per task). ``Fix'': the attention
temperature of Eq.~\ref{eq:temp} plus a decay stretch on the long-memory KDA channels (Appendix~\ref{app:pretrain}).}
\label{tab:pretrain}
\end{table}

\paragraph{Decay stretch.} KDA computes a per-channel log-decay $g_{t,c} = -e^{A}\,\mathrm{softplus}(\alpha_{t,c} +
b_c)$. For $L > T$, let $s = 2L/T$. A capped bias shift $\delta = \ln\min(L/T, 2)$ slows slow channels by about
$e^{\delta}$: $g'_{t,c} = -e^{A}\,\mathrm{softplus}(\alpha_{t,c} + b_c - \delta)$. A ramp gives the long-memory
channels the rest of the stretch: with $r_c = T\,\overline{|g_c|}$ from the native decays on the prompt,
$m_c = \mathrm{clip}\big((\ln\beta_f - \ln r_c)/\ln\beta_f, 0, 1\big)$ with $\beta_f = \min(128, T/128)$, and
$g''_{t,c} = g'_{t,c}\,\big(1 - m_c\,(1 - e^{\delta}/s)\big)$. Channels with $r_c \le 1$ end up about $s$ times
slower; channels that remember fewer than about $\max(128, T/128)$ tokens keep only the mild shift. This mirrors YaRN's rule of
interpolating low rotary frequencies while keeping high ones. The attention temperature is Eq.~\ref{eq:temp}.
Both are elementwise; prefill and decode latency stay within $\pm$2\% of native from 32k to 1M tokens.

\begin{table}[h]
\centering\small
\setlength{\tabcolsep}{4pt}
\adjustbox{max width=\textwidth}{%
\begin{tabular}{lrrrrr}
\toprule
setting (ratio) & in-window & native & NoPE+fix & RoPE+YaRN & $\Delta$ \\
\midrule
s1 @8k (2$\times$) & 56.6 & 43.9 & 50.3 & 38.8 & +11.5 \\
s1 @16k (4$\times$) & 56.6 & 24.5 & 38.8 & 33.4 & +5.4 \\
s2 @16k (2$\times$) & 52.5 & 39.7 & 53.0 & 38.2 & +14.8 \\
s2 @32k (4$\times$) & 52.5 & 21.0 & 42.5 & 33.7 & +8.8 \\
s3 @32k (2$\times$) & 45.9 & 24.8 & 43.5 & 31.8 & +11.7 \\
s3 @64k (4$\times$) & 45.9 & 12.0 & 33.7 & 24.1 & +9.6 \\
s4 @32k (2$\times$) & 47.2 & 32.1 & 45.8 & 31.9 & +13.9 \\
s4 @64k (4$\times$) & 47.2 & 13.2 & 34.0 & 22.5 & +11.5 \\
s5 @64k (2$\times$) & 40.4 & 29.9 & 40.9 & 24.2 & +16.7 \\
s5 @128k (4$\times$) & 40.4 & 14.1 & 34.1 & 20.0 & +14.1 \\
s6 @128k (2$\times$) & 33.2 & 21.4 & 39.1 & 18.3 & +20.8 \\
s6 @256k (4$\times$) & 33.2 & 12.4 & 28.0 & 15.6 & +12.4 \\
s7 @256k (2$\times$) & 29.6 & 13.7 & 34.9 & 14.8 & +20.1 \\
s7 @512k (4$\times$) & 29.6 & 10.6 & 18.8 & 10.1 & +8.7 \\
\bottomrule
\end{tabular}}
\caption{The pretrained 3B KDA hybrid at 2$\times$ and 4$\times$ its trained length (RULER, 50 samples per
task). $\Delta$ = NoPE + fix $-$ RoPE + YaRN. With 200 samples on identical prompts: s5 @64k +15.5
\ci{14.1}{17.0}, s5 @128k +14.1 \ci{12.7}{15.5}, s6 @128k +19.0 \ci{17.7}{20.2}.}
\label{tab:grid}
\end{table}

\paragraph{In-window comparison.} NoPE minus RoPE (both native) is positive in all 24 cells up to each stage's
trained length; at the trained length it is +7.4, +10.1, +6.0, +6.6, +6.2, +11.0 and +8.4 for s1--s7.

\paragraph{Relation to Kimi Linear.}\label{app:kimi} Kimi Linear \citep{kimi2025linear} pretrains a 3:1 KDA--MLA
hybrid with NoPE in every MLA layer and leaves position and recency to the KDA layers, the same division of labour
as ours. Three of its choices bear on our results, and on one of them we disagree.

\emph{Gate granularity.} Kimi Linear treats gated delta-rule layers as a learned, data-dependent positional
encoding, and motivates KDA's per-channel decay by the per-dimension frequencies of RoPE, which GDN's per-head
scalar decay lacks. Inside the window that scalar decay suffices for upcycling: our GDN hybrids without RoPE stay
within 2.3 RULER points of their RoPE twins up to 64k or ahead (at 1B within 3.0 in all but one cell; the 8B 50\%
hybrid is the exception, App.~\ref{app:more}). Past the window, granularity alone does not
decide whether memory fails. The per-channel KDA decays of our pretrained hybrids fail too, in the opposite
direction (the slowest channels forget too soon), while the upcycled per-head GDN decays remember too long. Both
fixes act on the same quantity, each unit's memory relative to $T$: the floor per head because GDN's decay is per
head, and the decay stretch per channel because KDA's is. Since the error has opposite signs in the two
settings, we tentatively attribute its direction to how the decays were obtained (layer-wise from attention at 2k, then
distillation, against pretraining at each $T$) rather than to the gate's granularity. The replayed GDN weights
support this: the long-memory heads are already in the Stage-0 GDN model (App.~\ref{app:diag}). So does an upcycled
KDA hybrid, which remembers too long like the GDN ones and needs the floor, applied per channel (App.~\ref{app:blocks}).

\emph{Layout.} Kimi Linear interleaves uniformly, so every attention layer has linear layers directly below it.
CARVE instead puts attention layers next to each other (runs of up to six in the 50\% layouts), and those
hybrids still stay close to their RoPE twins in the window and lead at 256k, so NoPE attention does not need a
linear layer immediately below it. Linear probes show how position reaches such runs: it is absent from the
embeddings, written by the first GDN layer and carried through the residual stream across a run of six MLA layers
($R^2$ 0.94 to 0.86; App.~\ref{app:diag}). Kimi Linear chooses its 3:1 ratio by perplexity and its uniform placement
for simpler cache management, and does not ablate placement \citep{kimi2025linear}. For upcycling, placement
matters: a NoPE hybrid with its uniform 3:1 layout trails CARVE by 15.6 RULER points at 8k, and it collapses past
$T$ too (App.~\ref{app:more}), so the layout does not explain why Kimi Linear extrapolates and ours do not.

\emph{Extrapolation.} Kimi Linear finds NoPE better than its RoPE variant on long-context benchmarks and credits a
more balanced positional bias across depth, ``which improves robustness and extrapolation at long ranges''. We
agree inside the window: NoPE beats RoPE at $T$ in all seven pretraining stages, and the upcycled NoPE hybrids
stay close to or ahead of their twins up to 64k. Beyond the window our results are in tension with theirs. Kimi Linear's
comparison is at 128k, and its 1.4T-token models follow Kimi K2's long-context phase \citep{kimi2025k2}, which
trains at 32k and reaches 128k with YaRN; if that applies, its NoPE model scores 84.3 RULER at four times its
trained length without any length fix. Natively, ours do not: the upcycled 8k NoPE hybrids fall to 10--17 RULER
at 32k--64k, below RoPE + YaRN (Table~\ref{tab:removal}), and the pretrained KDA hybrids keep 46--78\% of their
score at 2$\times T$ and 26--43\% at 4$\times T$ (Table~\ref{tab:grid}); our NoPE lead past the window appears only
with the floor or decay stretch plus the temperature. We cannot test the cause at their scale. Plausible
differences are training size (1.4T tokens, with a long-context phase sized for K2, against our 104.5B in total
and 1.5B per long stage), data (the K2 corpus against FineWeb-Edu) and Kimi Linear's mixture-of-experts layers;
our KDA layers, like theirs, have short convolutions and gated output norms. Our claims
are therefore limited to our settings: in them, native NoPE hybrids do not extrapolate far past $T$, and the
length fixes are needed.

\end{document}